\documentclass{article}
\usepackage[a4paper, total={6in, 8in}]{geometry}
\usepackage{graphicx, mathtools, amsmath, amssymb, amsthm, mathtools}
\newtheorem{theorem}{Theorem}[section]
\newtheorem{lemma}{Lemma}[section]

\theoremstyle{definition}

\newtheorem{assumption}{Assumption}
\newtheorem{corollary}[theorem]{Corollary}
\theoremstyle{example}

\usepackage[backend=bibtex,style=alphabetic]{biblatex}
\usepackage{tcolorbox}
\usepackage{helvet,url, hyperref, amsmath}
\usepackage{algorithm}
\usepackage{algpseudocode}
\usepackage{authblk}
\usepackage{subcaption}

\DeclareMathOperator*{\argmin}{argmin}

\title{Weighted Entropic Optimal Transport: iterative learning algorithm for data quality scoring}

\author[1]{Yaroslav Averyanov \thanks{Corresponding author.
Email: yaroslav.averyanov2@huawei.com}}
\author[2]{Petr Ostroukhov}
\author[3]{Lyudmila Zavadskaya}
\author[1]{Dmitry Rodin}
\author[1]{Dmitry Shmelkin}
\author[1]{Xionggao Zou}
\author[1]{Ting Yi Wu}
\author[1]{Xin Chen}
\author[1]{Zhimeng Zhong}

\affil[1]{Huawei Technologies Ltd}
\affil[2]{MIRAI, Moscow, Russia}
\affil[3]{Applied AI Institute, Moscow, Russia}

\date{December 2026}

\begin{document}

\maketitle

\begin{abstract}
    %This paper presents a new iterative learning algorithm for choosing the  weights to deal with the problem of distribution mismatch between source and target distributions. The algorithm is based on Entropy-regularized Optimal Transport. Under a mild (sub-gaussian) assumption on the underlying distributions, we proved this algorithm to be statistically optimal. In addition to that, we present data quality simulation results that support theoretical optimality.
%
    In this paper, we introduce Weighted Entropic Optimal Transport (WEOT), which learns sample weights on the probability simplex by minimizing the KL-regularized entropic optimal transport objective to deal with the problem of source/target distribution mismatch. To find the weights, we develop a relatively-smooth Mirror Descent algorithm with respect to the negative entropy. We prove that the function to optimize is $L$-relatively smooth and $\lambda$-relatively strongly convex with respect to the entropy, yielding projection-free updates with global linear convergence. Under a bounded, symmetric, conditionally negative definite cost function, we exploit the RKHS structure of the Gibbs kernel to establish a dimension-free $\mathcal{O}(n^{-1/2})$ finite-sample excess-risk bound, avoiding the $n^{-1/d}$ curse of dimensionality. In addition to that, we present data quality simulation results that support our theory. 
\end{abstract}

\section{Introduction}
The problem of Optimal Transport is ubiquitous in Machine Learning \cite{frogner2015learning, genevay2018learning}. The major breakthrough came with the introduction of entropy regularization into the optimal transport problem \cite{cuturi2013sinkhorn, gabriel2019computational}. This regularization is defined by augmenting the standard optimal transportation problem by a penalization term based on relative entropy, defined between two probability measures $P$ and $Q$ as $H(P \lvert Q) = \int \log \left( \frac{dP}{dQ}(x) \right)dP(x)$ if $P$ is absolutely continuous with respect to $Q$, $P \ll Q$, and $+\infty$ otherwise. Given two probability measures $P, Q \in \mathcal{P}(\mathbb{R}^d), \epsilon > 0$, and a cost function $C: \mathbb{R}^d \times \mathbb{R}^d \to [0, + \infty)$, the resulting Entropic Optimal Transport (EOT) problem is 
\begin{equation*}
    \text{OT}_{\epsilon}(P, Q) = \underset{\pi \in \Pi(P, Q)}{\min}\int_{\mathbb{R}^d \times \mathbb{R}^d}C(x, y)d\pi(x,y) + \epsilon H(\pi \lvert P \otimes Q), \ \ \ \epsilon > 0,
\end{equation*}
where $\Pi(P, Q)$ denotes the set of couplings between $P$ and $Q$, $H(\pi \mid P \otimes Q)$ is called the relative entropy regularizer. Alongside its computational virtues, entropic regularization also brings substantial statistical benefits: entropically regularized transportation costs enjoy faster convergence rates than their unregularized counterparts, even in high dimensions, making them useful for estimation tasks \cite{genevay2019sample, mena2019statistical, chizat2020faster}.

Selecting a target-aligned subset $S \subset \mathcal{D}_P$ of size $k$ from a massive source pool $\mathcal{D}_P = \{ x_i^P \}_{i=1}^{n_P}$ to match a smaller target dataset $D_Q = \{ x_j^Q \}_{j=1}^{n_Q}$ is an empirical measure approximation problem under distribution shift. There are three primary paradigms on how to solve that problem: density-ratio importance weighting and resampling, such as KL-divergence minimization (KLIEP) \cite{sugiyama2007direct} or Data Selection via Importance Resampling (DSIR) \cite{xie2023data}, Kernel Mean Matching \cite{huang2006correcting, gretton2009covariate}, and Entropic Optimal Transport (EOT)  for domain alignment \cite{genevay2019sample, guo2022learning, just2023lava}.

%\textbf{Contribution. }In this paper, we introduce a new paradigm that we call Weighted Entropic Optimal Transport (WEOT) for target-aligned subset selection. This paradigm relies on solving a convex optimization problem by means of Mirror Descent iterative algorithm \cite{nemirovskij1983problem, lu2018relatively}. We prove that the sample weights obtained by Mirror Descent are statistically optimal in the fixed-design as well as random-design settings. Besides that, we provide simulation results on real-world data.

\textbf{Contribution. }In this paper, we introduce \textit{Weighted Entropic Optimal Transport (WEOT)}, a new framework for target-aligned sample reweighting on the probability simplex. WEOT minimizes a KL-regularized entropic optimal transport objective via a Relatively-Smooth Mirror Descent algorithm \cite{nemirovskij1983problem,lu2018relatively}; we prove that the objective function is $L$-relatively smooth and $\lambda$-relatively strongly convex with respect to the negative entropy, yielding projection-free updates with a fast linear convergence for all $\lambda > 0$. Furthermore, we establish non-asymptotic, dimension-free $\mathcal{O}(n^{-1/2})$ excess-risk guarantees for the resulting weights in both fixed-design and random-design settings. Finally, we validate our optimization and statistical bounds through real-world data-selection experiments.

\textbf{Outline of the paper. }The organization of the paper is as follows. First, in Section \ref{sec:statistical_model_notation}, we introduce the background on Entropic Optimal Transport. Then in Section \ref{sec:fixed_design_problem}, we formulate the convex problem of Weighted Entropic Optimal Transport, where we describe the updates of Mirror Descent algorithm. Next, in Section \ref{subsec:theoretical_optimality_fixed_design}, under the fixed-design setup, we provide a theoretical result on the excess risk of the proposed iterative learning algorithm. This result guarantees that the excess risk is bounded by $\mathcal{O}\left( 1/\sqrt{n} \right)$, which means that the Mirror Descent escapes the so-called curse of dimensionality, already proved by \cite{mena2019statistical, genevay2019sample} for the usual Entropic Optimal Transport. There, we explain how to choose the hyperparameters of the algorithm properly. In Section \ref{sec:random_design}, we transfer the fixed-design result into the random design, where the source data points $\{X_i\}_{i \leq n}$ are considered random, by means of \textit{reproducing kernel Hilbert space} (RKHS). In Section \ref{sec:experiments}, we provide simulation results that illustrate the efficiency of the algorithm on real-world data in comparison with other methods that deal with distribution shift, such as kernel mean matching \cite{huang2006correcting, gretton2009covariate} and KLIEP \cite{sugiyama2007direct}. All technical proofs are in Appendix.

\section{Statistical model and notation} \label{sec:statistical_model_notation} 
\subsection{Probabilistic model and notation} 

Let $P, Q \in \mathcal{P}\left( \mathbb{R}^d \right)$ be two probability measures on $\mathbb{R}^d$ and assume that $\{ X_i \}_{i \leq n}$ are i.i.d. from $P^n$ (source distribution), and $\{ Y_i \}_{i \leq n}$ are i.i.d. from $Q^n$ (target distribution), with $X_i, Y_i \in \mathcal{X} \subseteq \mathbb{R}^d, \ i = 1, \ldots, n$, then define the empirical distributions
\begin{equation} \label{discrete_distributions}
    \widehat{P}_n = \frac{1}{n}\sum_{i=1}^n \delta_{X_i}, \ \ \ \ \ \ \widehat{Q}_n = \frac{1}{n}\sum_{i=1}^n \delta_{Y_i}, 
\end{equation}
where $\delta_{X_i}$ is the Dirac delta measure at a single point $X_i$. We define the Kantorovich optimal transport cost \cite{gabriel2019computational, villani2021topics} between $P$ and $Q$ as 
\begin{equation} \label{wasserstein}
    W(P, Q) = \underset{\pi \in \Pi(P, Q)}{\inf}\left[ \int_{\mathcal{X} \times \mathcal{X}} C(x, y)d\pi(x, y) \right],
\end{equation}
where $\Pi(P, Q)$ is the set of all joint distributions with marginals equal to $P$ and $Q$, respectively, and $C(x, y): \mathbb{R}^d \times \mathbb{R}^d \to [0, +\infty)$ is the cost function. Notice that when the cost function $C(x,y)=d(x,y)^p$ ($p \geq 1$), where $d(x,y)$ is some metric on $\mathcal{X}$, the Kantorovich optimal transport cost is called the $p$-Wasserstein distance between $P$ and $Q$ \cite{genevay2019sample, mena2019statistical}. The entropy-regularized version of the Kantorovich optimal transport cost \cite{cuturi2013sinkhorn, gabriel2019computational, genevay2019sample} is
\begin{equation} \label{ot_epsilon}
    %\text{OT}_{\epsilon}(P, Q) = \underset{\pi \in \Pi(P, Q)}{\inf}\left[ \int_{\mathcal{X} \times \mathcal{Y}} C(x, y)d\pi(x, y) + \epsilon H(\pi \mid P \otimes Q)\right],
    \text{OT}_{\epsilon}(P, Q) = \inf_{\pi \in \Pi(P, Q)} \left[ \iint_{\mathcal{X} \times \mathcal{X}} C(x, y) d\pi(x, y) + \epsilon \left( \iint_{\mathcal{X} \times \mathcal{X}} \pi(x,y) \log \pi(x,y) dx dy - 1 \right) \right],
\end{equation}
where $\epsilon > 0$ and the second summand is the entropy regularizer. 

\textbf{Notation. } Throughout the paper, $\lVert \cdot \rVert$ and $\langle \cdot, \cdot \rangle$ are the usual Euclidean norm and inner product in $\mathbb{R}^n$, while $\langle A, B \rangle_F$ is the Frobenuis inner produce between matrices $A, B \in \mathbb{R}^{n\times n}$. $\text{int}(X)$ is the interior of a subset $X \subseteq \mathbb{R}^d$. We shall write $a_n \lesssim b_n$ whenever $a_n \leq c b_n$ for some constant $c > 0$ for all $n \geq 1$. $a_n \gtrsim b_n$ whenever $a_n \geq c b_n$ for some constant $c > 0$ for all $n \geq 1$. Similarly, $a_n \asymp b_n$ means $a_n \lesssim b_n$ and $a_n \gtrsim b_n$. $[M] = \left\{ 1, \ldots, M \right\}$ for any $M \in \mathbb{N}$. $c_{x, y, z}$ or $c(x, y, z)$ means that the constant $c$ depends on quantities $x, y, z$. Besides that, $\mathbf{1}_n = (1, \ldots, 1)^\top$. 

\subsection{Weighted Entopic Optimal Transport, main quantities}

Assume that there exists $w = (w_1, \ldots, w_n) \in \mathbb{R}^n$ such that $w_i \geq 0$ and $\sum_i w_i = 1$, where each $w_i$ can potentially depend on $\{ X_j, Y_j \}_{j\leq n}$, and each $w_i$ represents how close $X_i$ is to the target distribution. Thus, define the following \textit{weighted empirical source distribution} 
\begin{equation}
    \widehat{P}_w = \sum_{i=1}^n w_i \delta_{X_i}.
\end{equation}

Along the paper, we measure how well the weighted source distribution $\widehat{P}_w$ approximates the target distribution in two ways, i.e. the fixed-design and random-design settings. First, assume that $\{ X_i \}_{i \leq n}$ are \textit{fixed} and the target distribution is the discrete one $\widehat{Q}_n$, then introduce the following notation for the empirical Optimal Transport error: 
\begin{equation} \label{eq:main_optimization_ot}
    \widehat{R}(w) \coloneq \text{OT}_{\epsilon}(\widehat{P}_w, \widehat{Q}_n) = \underset{\pi \in \Pi(w, q)}{\min}\langle C, \pi \rangle_F + \epsilon \sum_{i, j}\pi_{ij}(\log \pi_{ij} - 1), \ \ \ \epsilon > 0,
\end{equation}
where 
\begin{equation*}
    \Pi(w, q) = \left\{ \pi \in \mathbb{R}^{n \times n} \mid \pi \geq 0, \ \pi \mathbf{1}_n = w, \ \pi^{\top}\mathbf{1}_n = q = \left( \frac{1}{n}, \ldots, \frac{1}{n} \right)  \right\}.
\end{equation*}
Second, when the target distribution is continuous, we have 
\begin{equation}
    \Pi(\widehat{P}_w, Q) = \{ \pi \in \mathcal{P}(\mathcal{X} \times \mathcal{X}) \mid \pi(A \times \mathcal{X}) = \widehat{P}_w(A), \ \pi(\mathcal{X} \times B) = Q(B) \},
\end{equation}
and
\begin{equation}
    R(w) \coloneqq \text{OT}_{\epsilon}(\widehat{P}_w, Q) = \underset{p_i(y)}{\min} \sum_{i=1}^n \int_{\mathcal{X}}C(X_i, y)p_i(y)dQ(y) + \epsilon \sum_{i=1}^n \int_{\mathcal{X}}p_i(y)\left( \log \left( \frac{p_i(y)}{w_i} \right) - 1 \right)dQ(y).
\end{equation}
The error $R(w)$ represents how close the empirical weighted distribution $\widehat{P}_w$ is to the population target distribution $Q$. Thus, our goal is to minimize this error. It can be viewed as the prediction error in the usual statistical sense (see \cite{wainwright2019high}). More precisely, it is possible to decompose $R(w)$ into the estimation (statistical) and computational (optimization) error (cf. Section \ref{sec:error_decomposition}).

\subsection{Related work}
The idea of deciding which data point in the source distribution is relevant to the target distribution has already been considered in the literature. For example, classical procedures, such as importance weighting / density ratio estimation \cite{shimodaira2000improving},  kernel mean matching \cite{gretton2009covariate}, Optimal transport for domain alignment, and model-aware data selection \cite{xia2024less, gu2025data}, are popular choices when dealing with distribution shift. Let us consider them in more detail.

\textbf{Importance weighting/density ratio estimation.} Classical adaptation under covariate shift seeks importance weights $w^*(x) = dQ(x) / dP(x)$ so that reweighted empirical risk minimization recovers an unbiased estimate of target risk \cite{shimodaira2000improving}. In contrast, direct density ratio estimators optimize divergence objectives directly, including KL-divergence minimization \cite{sugiyama2007direct} and least-squares $\chi^2$ estimation \cite{kanamori2009least}. In natural language processing (NLP) and large language models (LLM) continual pre-training, the popular choices are cross-entropy difference filtering \cite{moore2010intelligent} and hashed $n$-gram importance resampling without replacement \cite{xie2023data}. By replacing $f$-divergence ratios with an entropic optimal transport objective, our WEOT formulation remains well-posed across disjoint supports and couples source weights globally to the target geometry.

\textbf{Kernel mean matching (KMM).} KMM \cite{huang2006correcting, gretton2009covariate} avoids explicit density-ratio modeling by choosing simplex weights $w \in \Delta_n$ that minimize the squared Maximum Mean Discrepancy $\text{MMD}_k^2(\widehat{P}_w, \widehat{P}_n)$ in a reproducing kernel Hilbert space $\mathcal{H}$ associated with a reproducing kernel $k$ \cite{aronszajn1950theory, berlinet2011reproducing}. KMM exhibits critical limitations at LLM pre-training scale: its convergence rates can become arbitrarily slow under kernel misspecification \cite{yu2012analysis}, high-dimensional RBF kernels are highly sensitive to bandwidth selection, and forming the $n \times n$ Gram matrix incurs prohibitive $O(n^2)$ memory. 

\textbf{Optimal transport (OT) for domain alignment.} Recent work shifts toward OT-based data valuation and selection: LAVA \cite{just2023lava}
scores examples using calibrated dual potentials around fixed uniform weights, \cite{guo2022learning} optimize $\min_{w \in \Delta_n} \mathrm{OT}_\epsilon(\widehat{P}_w, \widehat{Q}_n)$ for imbalanced classification without regularization. Theoretically, \cite{rigollet2018entropic} proved that unpenalized $\min_w\mathrm{OT}_\epsilon(\widehat{P}_w, \widehat{Q}_n)$ is equivalent to nonparametric maximum-likelihood deconvolution. In \cite{le2021robust}, the authors added the Kullback-Leibler penalty to the unregularized optimal transport to deal with outliers, while \cite{genevay2019sample} and \cite{mena2019statistical} established dimension-free $O(n^{-1/2})$ sample complexity for entropy-regularized optimal transport.

\textbf{Model-aware data selection.} A complementary body of work selects LLM training data using model-specific losses, gradients, or optimization trajectories \cite{xia2024less, yu2024mates, gu2025data}. Closely related to our work, PDS \cite{gu2025data} casts data selection as an optimal-control problem solved via Pontryagin's Maximum Principle along proxy pre-training trajectories and distills the resulting scores into a regressor. The main drawbacks of the method is that it requires proxy model training, checkpoint-dependent gradient or Hessian-vector computations, and complete re-solving whenever the target distribution changes -- an overhead that can exceed targeted continual pre-training budgets. In contrast, WEOT is completely model- and checkpoint-agnostic, operates directly on reusable dense embeddings across architectures and target shifts, provides rigorous convexity and generalization bounds.

\section{Fixed-design problem} \label{sec:fixed_design_problem}

Let us start describing the main problem we will be solving in the fixed-design setting as follows.
\begin{tcolorbox}
%\[
\begin{equation}\label{main_problem}
    \min_{w \in \Delta_n} \left[ \text{OT}_{\epsilon}(\widehat{P}_w, \widehat{Q}_n) + \lambda \cdot \widehat{\text{KL}}(\widehat{P}_w, \widehat{P}_n) \right],
%\]
\end{equation}
where $\Delta_n \coloneq \{ w \in \mathbb{R}^n: w_i \geq 0, i=1,\ldots, n; \ \sum_{i=1}^n w_i = 1\}$, and $\widehat{\text{KL}}(\widehat{P}_w, \widehat{P}_n) = \sum_{i=1}^n w_i \log \left( \frac{w_i}{1/n} \right) = \sum_{i=1}^n w_i \log (n w_i)$.
\end{tcolorbox}
\textbf{Remark.} We will make some remarks on the optimization problem from Eq. (\ref{main_problem}). Introduce the function one needs to minimize 
\begin{equation}
    \widehat{F}_{\lambda}(w) \coloneq \widehat{R}(w) + \lambda \cdot  \widehat{\text{KL}}(\widehat{P}_w, \widehat{P}_n).
\end{equation}
Notice that minimizing the "empirical error" $\text{OT}_{\epsilon}(\widehat{P}_w, \widehat{Q}_n)$ alone ($\lambda = 0$) over $w \in \Delta_n$ is equivalent to nonparametric maximum likelihood estimation of a Gibbs mixture under kernel $K_{ij} = e^{-C_{ij} / \epsilon}$ (see \cite{rigollet2018entropic}). Because solutions of problem (\ref{main_problem}) with $\lambda = 0$ on the simplex are generically sparse, unpenalized EOT collapses probability mass onto a small subset of source points closest to $\widehat{Q}_n$, inflating finite-sample variance. Thus, the term $\widehat{\text{KL}}(\widehat{P}_w, \widehat{P}_n)$ works as a regularization term to avoid sparse solutions. From the optimization point of view, for any $\lambda > 0$, the function $\widehat{F}_{\lambda}(w)$ is $\lambda$-strongly convex w.r.t. the $\lVert \cdot \rVert_1$ and $\lVert \cdot \rVert_2$ norms, with a unique minimizer $\widehat{w}^* \in \Delta_n$. Besides that, $\widehat{w}^* \in \text{int}(\Delta_n)$, $\widehat{F}_{\lambda} \in C^{\infty}(\text{int}(\Delta_n))$, and $\widehat{F}_{\lambda}$ is not globally Euclidean $L$-smooth on $\Delta_n$ (the Hessian of $\widehat{\text{KL}}$ diverges as $w_i \to 0^{+}$).  

\subsection{Main assumptions}

From the initial probabilistic model given by Eq. (\ref{discrete_distributions}) and (\ref{ot_epsilon}), we make the following assumptions.
\begin{assumption} \label{a1}
$Q$ is a $\sigma^2$-subgaussian probability measure. We say that a distribution $\mu \in \mathcal{P}(\mathbb{R}^d)$ is $\sigma^2$-subgaussian for $\sigma \geq 0$ if $\mathbb{E}_\mu e^{\frac{\lVert X \rVert^2}{2d\sigma^2}} \leq 2$.
\end{assumption}

\begin{assumption} \label{a2}
%Define the matrix $C \in \mathbb{R}^{n \times n}$ s.t. $C_{ij} = C(X_i, Y_j)$ for any $i, j = 1, \ldots, n$, then there exists $C_{\text{max}} = \underset{i,j=1, \ldots, n}{\max}[C_{ij}] < \infty$.
Cost function $C(x, y): \mathcal{X} \times \mathcal{X} \to [0, +\infty)$ is bounded, symmetric, and conditionally negative definite (CND), meaning 
\begin{itemize}
    \item $C(x, y) = C(y, x)$ for all $x, y \in \mathcal{X}$, and $C(x, y) \leq C_{\max} < + \infty$ for all $x, y \in \mathcal{X}$.
    \item For every $m \geq 1$, every $x_1, \ldots, x_m \in \mathcal{X}$, and every $a_1, \ldots, a_m \in \mathbb{R}$ satisfying $\sum_{i=1}^m a_i = 0$, 
    \begin{equation} \label{eq:cnd}
        \sum_{i=1}^m \sum_{j=1}^m a_i a_j C(x_i, x_j) \leq 0.
    \end{equation}
\end{itemize}
\end{assumption}
Let us discuss the above assumptions. First, Assumption \ref{a1} is standard in literature \cite{mena2019statistical, rigollet2025sample, genevay2019sample}. In particular, \cite{genevay2019sample} and \cite{rigollet2025sample} made an assumption that $P$ and $Q$ has a bounded support, which is a specific case of subgaussian probability measures (see \cite{vershynin1945high}). As for Assumption \ref{a2}, \cite{rigollet2025sample} considered the case $C(x, y) = \lVert x - y \rVert^2$ when $\lVert x \rVert \leq 1/2$ and $\lVert y \rVert \leq 1/2$, and \cite{genevay2019sample} made an assumption that $C(x,y)$ is infinitely continuously differentiable, $L$-Lipshitz on a bounded domain, which implies boundness in Assumption \ref{a2}. The CND bound in Eq. (\ref{eq:cnd}) implies that the Gibbs EOT kernel $\mathbb{K}_{\epsilon}(x, y) = \exp(-C(x, y) / \epsilon)$ is a reproducing kernel (see Section \ref{sec:random_design} and Theorem \ref{th:sch}).

\subsection{Error decomposition} \label{sec:error_decomposition}
Further introduce
\begin{itemize}
    \item $\widehat{w}^{(T)}$: \text{ the weights our algorithm outputs at step }T \text{ of an iterative algorithm},
    \item $\widehat{w}_{\lambda}^{*}$: \text{ the absolute best weights for our sample, i.e. }$\widehat{w}_{\lambda}^* = \underset{w\in \Delta_n}{\text{argmin}}[\widehat{F}_{\lambda}(w)]$,
    \item $\widehat{w}^*$: \text{ the theoretical best weights for the infinite population, i.e. }$\widehat{w}^* = \underset{w \in \Delta_n}{\text{argmin}}[R(w)]$.
\end{itemize}
Notice that if one uses an iterative optimization algorithm for solving (\ref{main_problem}), then at iteration $T$, we can make the following decomposition
\begin{equation*}
    R(\widehat{w}^{(T)}) - R(\widehat{w}^*) = \underbrace{[R(\widehat{w}^{(T)}) - \widehat{F}_{\lambda}(\widehat{w}^{(T)})]}_{\text{Part A}} + \underbrace{[\widehat{F}_{\lambda}(\widehat{w}^{(T)}) - \widehat{F}_{\lambda}(\widehat{w}_{\lambda}^*)]}_{\text{Part B}} + \underbrace{[\widehat{F}_{\lambda}(\widehat{w}_{\lambda}^*) - \widehat{F}_{\lambda}(\widehat{w}^*)]}_{\text{Part C}} + \underbrace{[\widehat{F}(\widehat{w}^*) - R(\widehat{w}^*)]}_{\text{Part D}}.
\end{equation*}
Let us analyze all the parts one by one. Notice that \text{Part B} is the Optimization error, and $\text{Part C} \leq 0$. Besides that, since $\widehat{F}_{\lambda}(w) = \widehat{R}(w) + \lambda \cdot \widehat{\text{KL}}(\widehat{P}_w, \widehat{P}_n)$,
\begin{align*}
        \text{Part A} &= R(\widehat{w}^{(T)}) - \widehat{R}(\widehat{w}^{(T)}) - \lambda \cdot \widehat{\text{KL}}(\widehat{P}_{\widehat{w}^{(T)}}, \widehat{P}_n),\\
        \text{Part D} &= \widehat{R}(\widehat{w}^*) + \lambda \cdot \widehat{\text{KL}}(\widehat{P}_{\widehat{w}^*}, \widehat{P}_n) - R(\widehat{w}^*).
    \end{align*}
Because $\widehat{\text{KL}}$ term is always non-negative, 
\begin{align*}
    R(\widehat{w}^{(T)}) - R(\widehat{w}^*) &\leq \text{Optimization Error} + [R(\widehat{w}^{(T)}) - \widehat{R}(\widehat{w}^{(T)})] + [\widehat{R}(\widehat{w}^*) - R(\widehat{w}^*)] + \lambda \cdot \widehat{\text{KL}}(\widehat{P}_{\widehat{w}^*}, \widehat{P}_n)\\ &\leq \text{Optimization Error} + \underbrace{2 \cdot \underset{w \in \Delta_n}{\sup}\left| R(w) - \widehat{R}(w) \right|}_{\text{Statistical Error}} + \underbrace{\lambda \cdot \widehat{\text{KL}}(\widehat{P}_{\widehat{w}^*}, \widehat{P}_n)}_{\text{Bias error}}.
\end{align*}
Thus, the error term on the left hand side can be split into three terms: the estimation (statistical) error, the computational (optimization) error, and the bias term coming from $\widehat{\text{KL}}(\widehat{P}_{\widehat{w}^*}, \widehat{P}_n)$. In the next sections, we will bound each term in the decomposition.

\subsection{Mirror descent algorithm and optimization error bound}
We now present an iterative first-order algorithm for solving the KL-regularized
weighted entropic optimal transport problem
\begin{equation}
\label{eq:weot-opt}
    \min_{w \in \Delta_n} \widehat{F}_\lambda(w), \qquad
    \widehat{F}_\lambda(w) := g(w) + \lambda\,\widehat{\mathrm{KL}}(\widehat{P}_w, \widehat{P}_n),
\end{equation}
where $g(w) := \mathrm{OT}_\epsilon(\widehat{P}_w, \widehat{Q}_n)$,
$\widehat{\mathrm{KL}}(\widehat{P}_w, \widehat{P}_n) = \sum_{i=1}^n w_i \log(n w_i)$,
and $\epsilon, \lambda > 0$.

Classical projected gradient methods 
require $\widehat{F}_{\lambda}$ to have a globally Lipschitz-continuous gradient with respect to
the Euclidean norm. In Eq. (\ref{eq:weot-opt}), this assumption fails:
the Hessian of the KL regularizer is
$\nabla^2 \widehat{\mathrm{KL}}(\widehat{P}_w, \widehat{P}_n) = \mathrm{diag}(w_1^{-1}, \dots, w_n^{-1})$,
which diverges at the boundary $\partial \Delta_n$. 

The framework of \emph{relatively-smooth convex optimization}~\cite{lu2018relatively} resolves this geometric mismatch by measuring smoothness and strong convexity against a
differentiable convex reference function $h$ adapted to the domain geometry. For the probability simplex $\Delta_n$, the canonical choice is the negative Shannon entropy
\begin{equation} \label{eq:ref-entropy}
    h(w) := \sum_{i=1}^n w_i \log w_i, \quad
    B_h(w, w') := h(w) - h(w') - \langle \nabla h(w'),\, w - w' \rangle
    = \sum_{i=1}^n w_i \log\frac{w_i}{w'_i} = \widehat{\mathrm{KL}}(P_w,  P_{w'}),
\end{equation}
whose Hessian $\nabla^2 h(w) = \mathrm{diag}(w)^{-1}$ matches the singularity of
$\widehat{\mathrm{KL}}(\widehat{P}_w, \widehat{P}_n)$ identically. Recall from~\cite{lu2018relatively} that a twice continuously differentiable function $F$ on $\mathrm{int}(\Delta_n)$ is \emph{$L$-smooth} and \emph{$\mu$-strongly convex relative to $h$} on $\Delta_n$ if, for all $w \in \mathrm{int}(\Delta_n)$ and all tangent directions $d \in T\Delta_n := \{d \in \mathbb{R}^n : \mathbf{1}_n^\top d = 0\}$,
\begin{equation}
\label{eq:rel-smooth-def}
    \mu\, d^\top \nabla^2 h(w)\, d \;\le\; d^\top \nabla^2 F(w)\, d \;\le\; L\, d^\top \nabla^2 h(w)\, d.
\end{equation}

Applying the Bregman first-order method of~\cite{lu2018relatively} to $F_\lambda$ with
reference function $h(w) = \sum_{i=1}^n w_i \log w_i$ and step size $1/L$ ($L = L_g + \lambda$)
starts from the uniform initialization $\widehat{w}^{(0)} = \frac{1}{n}\mathbf{1}_n \in \mathrm{int}(\Delta_n)$
and generates iterates via
\begin{equation}
\label{eq:md-subproblem}
    \widehat{w}^{(t+1)} := \arg\min_{w \in \Delta_n}
    \Bigl\{ \langle \nabla \widehat{F}_\lambda(\widehat{w}^{(t)}),\, w - \widehat{w}^{(t)} \rangle
    + L\, \widehat{\mathrm{KL}}(w,  \widehat{w}^{(t)}) \Bigr\},
\end{equation}
where $\nabla F_\lambda(\widehat{w}^{(t)}) = f^*(\widehat{w}^{(t)}) + \lambda\bigl(\log(n \widehat{w}^{(t)}) + \mathbf{1}_n\bigr)$ and $f^*(\widehat{w}^{(t)}) \in \mathbb{R}^n$ is the optimal source dual potential solving $\mathrm{OT}_{\epsilon}(\widehat{P}_{\widehat{w}^{(t)}}, \widehat{Q}_n)$ computed via the Sinkhorn algorithm \cite{cuturi2013sinkhorn}. One can show that Eq. (\ref{eq:md-subproblem}) is equivalent to
\begin{equation}
\label{eq:md-closed-form}
    \widehat{w}_i^{(t+1)}
    = \frac{\bigl(\widehat{w}_i^{(t)}\bigr)^{1 - \lambda/L} \exp\!\bigl(-f_i^*(\widehat{w}^{(t)}) / L\bigr)}
           {\sum_{j=1}^n \bigl(\widehat{w}_j^{(t)}\bigr)^{1 - \lambda/L} \exp\!\bigl(-f_j^*(\widehat{w}^{(t)}) / L\bigr)},
    \qquad
    \log \widehat{w}^{(t+1)} = \log\mathrm{softmax}\!\left(
        \left(1 - \frac{\lambda}{L}\right)\log \widehat{w}^{(t)} - \frac{1}{L}\, f^*(\widehat{w}^{(t)})
    \right).
\end{equation}

\begin{figure}[!htb]
\centering
  \includegraphics[scale=0.49]{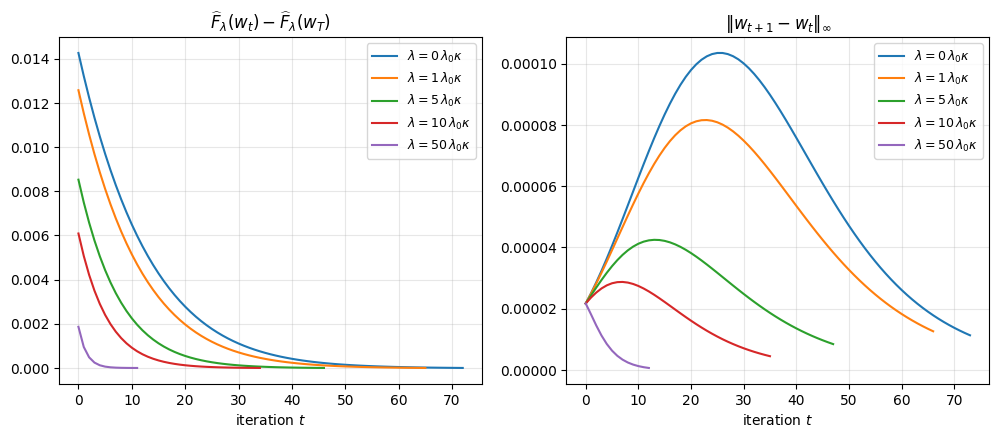}
  \caption{Mirror descent behavior depending on $\lambda$.}
  \label{fig:mirror_descent}
\end{figure}

Behavior of Mirror Descent optimizing $\widehat{F}_{\lambda}(w)$ for different values of $\lambda$ is shown in Figure \ref{fig:mirror_descent}. Some properties of~\eqref{eq:md-closed-form} deserve emphasis:
\begin{enumerate}
    \item Since $\widehat{F}_{\lambda}$ is $\lambda$ strongly convex, there exists the unique global minimizer $\widehat{w}^* \in \mathrm{int}(\Delta_n)$.
    \item One can show that $\{\widehat{F}_\lambda(\widehat{w}^{(t)})\}_{t \ge 0}$ is strictly monotonically decreasing until $\widehat{w}^{(t)} = \widehat{w}^*$.
\end{enumerate}

\begin{algorithm}[t]
\caption{Constant-Step-Size Relatively-Smooth Mirror Descent for KL-Regularized WEOT}
\label{alg:weot-md}
\begin{algorithmic}[1]
\Require Cost matrix $C \in \mathbb{R}^{n \times n}$, entropic regularization $\epsilon > 0$,
KL weight $\lambda > 0$, constant step size $\eta \in (0,\, 1/L]$,
stopping tolerance $\delta > 0$ (or iteration budget $T$).
\State Initialize $\widehat{w}^{(0)} = \frac{1}{n}\mathbf{1}_n$ and dual potentials $(f^{(0)}, g^{(0)}) \gets (0, 0)$.
\For{$t = 0, 1, 2, \dots, T-1$}
    \State Compute optimal source potential $f^*(\widehat{w}^{(t)})$ of $\mathrm{OT}_\epsilon(\widehat{P}_{\widehat{w}^{(t)}}, \widehat{Q}_n)$ via log-domain Sinkhorn warm-started from $(f^{(t)}, g^{(t)})$; store $(f^{(t+1)}, g^{(t+1)})$.
    \State Update log-weights in closed form:
    \[
        \log \widehat{w}^{(t+1)} \gets \log\mathrm{softmax}\!\Bigl(
            (1 - \eta\lambda)\log \widehat{w}^{(t)} - \eta\, f^*(\widehat{w}^{(t)})
        \Bigr),
        \qquad
        \widehat{w}^{(t+1)} \gets \exp\!\bigl(\log \widehat{w}^{(t+1)}\bigr).
    \]
    \If{$\|\widehat{w}^{(t+1)} - \widehat{w}^{(t)}\|_{\infty} \le \delta$} \textbf{stop} \EndIf
\EndFor
\Ensure Reweighting vector $\widehat{w}^{(t+1)} \in \mathrm{int}(\Delta_n)$.
\end{algorithmic}
\end{algorithm}

Optimization error of Mirror Descent in Eq.\eqref{eq:md-closed-form} can be bounded as follows.
\begin{tcolorbox}
    \begin{lemma} \label{lemma:optimization_error_kl_md}
     Under Assumption \ref{a2}. Denote $\tau = \frac{\exp(C_{\max} /\epsilon) - 1}{\exp(C_{\max} / \epsilon) + 1}$ and $L = \frac{\epsilon}{1 - \tau^2} + \lambda$, then after $T$ iterations of Mirror Descent,
        \begin{align*}
            \widehat{F}_{\lambda}(\widehat{w}^{(T)}) - \widehat{F}_{\lambda}(\widehat{w}_{\lambda}) &\leq \frac{\lambda \widehat{\text{KL}}(\widehat{P}_{\widehat{w}_{\lambda}}, \widehat{P}_{\widehat{w}^{(0)}})}{\left( 1 + \frac{\lambda}{L - \lambda} \right)^T - 1}\\
            &\leq \log n \left( 1 + \frac{\lambda}{L - \lambda} \right)^{-T} \cdot L.
        \end{align*}
    \end{lemma}
\end{tcolorbox}
The proof of Lemma \ref{lemma:optimization_error_kl_md} is given in Appendix \ref{appendix_proof_of_opt_error}. The main ingredient of the proof is Lemma \ref{lemma:lipschitz_constant} that states that $\text{OT}_{\epsilon}(\widehat{P}_w, \widehat{Q}_n)$ is strictly $L$-relatively smooth with respect to the KL divergence  After that, one can apply \cite[Theorem 3.1]{lu2018relatively} to get the bound. Thus, the optimization error decreases as $\mathcal{O}(e^{-cT})$, which is a fast linear rate of convergence.
\subsection{Upper bound on excess risk (fixed-design case)} \label{subsec:theoretical_optimality_fixed_design}
Let us start to describe the main theoretical result of the present paper. The following theorem applies to the estimator defined in Eq. (7).
\begin{theorem}[Final result in fixed-design case] \label{th:final_result_fixed_design}
Under Assumptions \ref{a1} and \ref{a2}, for any $\delta > 0$, with probability at least $1 - \delta$,
\begin{equation} \label{eq:final_result_fixed_design_1}
    R(\widehat{w}^{(T)}) - R(\widehat{w}^*) \leq \frac{c_{d, \epsilon, \sigma}}{\sqrt{n}} + c_1(d, \sigma) \sqrt{\frac{\log(1/\delta)}{n}} + c_2(d, \sigma)\frac{\log(1/\delta)}{n} + L \log n \left( 1 + \frac{\lambda}{L - \lambda} \right)^{-T} + \lambda\log n.
\end{equation}
Besides that,
\begin{equation} \label{eq:final_result_fixed_design_2}
    \mathbb{E}_{Q}[R(\widehat{w}^{(T)}) - R(\widehat{w}^*)] \leq \frac{c}{\sqrt{n}} + L\log n \left( 1 + \frac{\lambda}{L - \lambda} \right)^{-T} + \lambda \log n.
\end{equation}
\end{theorem}
\textbf{Remark.} Proof of Theorem \ref{th:final_result_fixed_design} is given in Appendix. To gain some intuition of the claim of Theorem \ref{th:final_result_fixed_design}, let us make some comments. First, in Eq. (\ref{eq:final_result_fixed_design_1}) and Eq. (\ref{eq:final_result_fixed_design_2}), the upper bound consists of three terms: the optimization error bound of $\mathcal{O}\left(\log n \left( 1 + \frac{\lambda}{L - \lambda}  \right)^{-T}\right)$, the statistical error bound of $\mathcal{O}\left( 1/\sqrt{n} \right)$, which is proved in Section \ref{appendix:proof_for_statistical_error} in Appendix and minimax-rate optimal \cite{donoho1991geometrizing}, and the bias error of $\mathcal{O}(\lambda \log n)$. Second, the bound in Eq. (\ref{eq:final_result_fixed_design_2}) depends on the hyperparameters $\lambda$ and $T$ that should be tuned properly. 

\subsection{Optimal value for $(T, \lambda)$}
In this Section, we describe how the hyperparameters $T$ and $\lambda$ needs to be chosen.
\begin{corollary} \label{main_corollary_fixed_design}
If a) $\lambda \asymp \frac{1}{\sqrt{n}\log n}$; b) $T \asymp L\sqrt{n}\log^2 n$, then 
\begin{align}
    \mathbb{E}_{Q}[R(\widehat{w}^{(T)}) - R(\widehat{w}^*)] 
    \leq \frac{c(d, \epsilon, \sigma^2)}{\sqrt{n}}.
\end{align}
\end{corollary}
\begin{proof}
    First of all, let us $\frac{c}{\sqrt{n}} \asymp \lambda \log n$, which leads to $\lambda \asymp \frac{1}{\sqrt{n}\log n}$. Now we look at the Optimization Error, set
    \begin{align*}
        L \log(n) \left( 1 + \frac{\lambda}{L - \lambda} \right)^{-T} &= \frac{c}{\sqrt{n}} \\
        \Longleftrightarrow \left( 1 - \frac{\lambda}{L} \right)^{T} &= \frac{c}{L\sqrt{n}\log (n)}\\
        \Longleftrightarrow T \log \left( 1 - \frac{\lambda}{L} \right) &= \log \left( \frac{c}{L \sqrt{n} \log (n)} \right)\\
        \Longleftrightarrow T &= \frac{\log \left( \frac{L\sqrt{n}\log n}{C} \right)}{-\log \left( 1 - \frac{\lambda}{L} \right)}.
    \end{align*}
    By definition of $L$-relative smoothness and $\lambda$-relative convexity, $\lambda/L < 1$. For any $x \in (0, 1)$, one has $x < -\log(1-x) < \frac{x}{1-x}$. Let $x = \lambda / L$. It yields
    \begin{equation*}
        \frac{\lambda}{L} < -\log\left( 1 - \frac{\lambda}{L} \right) < \frac{\lambda}{L - \lambda},
    \end{equation*}
    which implies 
    \begin{equation}
        \underbrace{\frac{L - \lambda}{\lambda} \log\left( \frac{L \sqrt{n} \log n}{C} \right)}_{\text{Lower Bound}} < T < \underbrace{\frac{L}{\lambda} \log\left( \frac{L \sqrt{n} \log n}{C} \right)}_{\text{Upper Bound}}.    
    \end{equation}
    Now we substitute our optimal regularization parameter $\lambda = \Theta\left(\frac{1}{\sqrt{n}\log n}\right)$ into both bounds, i.e.
    \begin{align*}
    T_{upper} &= \frac{L}{\lambda} \log\left( \frac{L \sqrt{n} \log n}{C} \right) = {\Theta}(L\sqrt{n}\log^2 (n)), \\
    T_{lower} &= \frac{L-\lambda}{\lambda}\log\left( \frac{L\sqrt{n}\log n}{C} \right) = {\Theta}(L\sqrt{n}\log^2 (n)).
    \end{align*}
\end{proof}
Our excess-risk bound $\mathrm{OT}_\epsilon(\widehat{P}_{\widehat{w}^{(T)}}, Q) - \inf_{w \in \Delta_n} \mathrm{OT}_\epsilon(\widehat{P}_w, Q) = \mathcal{O}(n^{-1/2})$ matches the standard dimension-free $\mathcal{O}(n^{-1/2})$ parametric sample-complexity rate of fixed-$\epsilon$ entropic optimal transport (\cite{mena2019statistical, genevay2019sample}) without incurring the curse of dimensionality.

\section{Random-design problem} \label{sec:random_design}
Now $\{ X_i \}_{i \leq n} \overset{i.i.d.}{\sim} P^n$ are indeed (random) i.i.d. from probabilitic measure $P \in \mathcal{P}(\mathbb{R}^d)$. Let us first define the weighted population measure $P_w$. In the fixed-design case, $w$ is a vector in $\Delta_n$, and the expectation of $h$ is
\begin{equation*}
    \mathbb{E}_{\widehat{P}_w}[h(X)] = \sum_{i=1}^n w_i h(X_i).
\end{equation*}
In the population (random-design) case, we introduce a weighting function $w(x)$, defined as the Radon-Nikodym derivative of the new measure $P_w$ with respect to $P$:
\begin{equation*}
    w(x) = \frac{dP_{w}}{dP}(x).
\end{equation*}
This function must satisfy
\begin{itemize}
    \item $w(x) \geq 0$ for all $x$.
    \item $\int w(x) dP(x) = 1$ (must integrate to $1$ over the population).
\end{itemize}
The population analogue $P_w$ is thus defined by how it acts on expectations.
\begin{equation}
    \mathbb{E}_{X \sim P_w}[h(X)] = \int h(x)dP_w(x) = \int h(x) w(x) dP(x) = \mathbb{E}_{X \sim P}[w(X)h(X)].
\end{equation}
%Define 
%\begin{align}
%    R(w) &= \text{OT}_{\epsilon}(P_w, Q),\\
%    F_{\lambda}(w) &= R(w) + \lambda \cdot \text{KL}(P_w \mid \mid P).
%\end{align}
%and let $w^* = \underset{w \in \mathcal{H}_k}{\text{argmin}} [R(w)]$, where $\mathcal{H}_k$ is a continuous function class defined in the next section.
%
\subsection{Reproducing Gibbs kernel and its associated RKHS}
Let us start by introducing a reproducing kernel Hilbert space (RKHS) denoted by $\mathcal{H}_{\mathbb{K}}$ \cite{aronszajn1950theory, berlinet2011reproducing, gu2013smoothing}. Such a RKHS $\mathcal{H}_{\mathbb{K}}$ is a class of functions associated with a reproducing kernel $\mathbb{K}: \mathcal{X} \times \mathcal{X} \to \mathbb{R}$ and endowed with an inner-product denoted by $\langle \cdot, \cdot \rangle_{\mathcal{H}_{\mathbb{K}}}$, and satisfying $\langle \mathbb{K}(\cdot, x), \mathbb{K}(\cdot, y) \rangle_{\mathcal{H}_{\mathbb{K}}} = \mathbb{K}(x, y)$ for all $x, y \in \mathcal{X}$. We will work with a particular reproducing kernel, i.e. the Gibbs kernel.
\begin{tcolorbox}
Let the base cost function be $C(x,y)$. We define the Gibbs Kernel associated with Entropic OT problem as:
\begin{equation}
    \mathbb{K}_{\epsilon}(x, y) = \exp \left( - \frac{C(x, y)}{\epsilon} \right).
\end{equation}
Notice that $\mathbb{K}_{\epsilon}(x,y) \leq 1$ for any $x, y \in \mathcal{X}$.
\end{tcolorbox}
By the Moore–Aronszajn theorem \cite{aronszajn1950theory}, the Gibbs kernel $\mathbb{K}_\epsilon(x, y) := e^{-c(x, y)/\epsilon}$ is a reproducing kernel—meaning there exists a unique RKHS $\mathcal{H}_{\mathbb{K}_\epsilon}$ with reproducing kernel $\mathbb{K}_\epsilon$—if and only if $\mathbb{K}_\epsilon: \mathcal{X} \times \mathcal{X} \to \mathbb{R}$ is symmetric and positive semi-definite (PSD). The next theorem supplies the exact characterization of when this holds in terms of the cost function $C$.
\begin{theorem}[\cite{schoenberg1938metric}] \label{th:sch}
    Let $\mathcal{X}$ be a non-empty set, and $\psi: \mathcal{X} \times \mathcal{X} \to \mathbb{C}$ be a kernel. $\psi$ is negative definite if and only if $\exp(-t \psi)$ is positive definite for any $t > 0$. 
\end{theorem}
Thus, Assumption \ref{a2} is a sufficient condition for the Gibbs kernel $\mathbb{K}_{\epsilon}$ to be a reproducing kernel.

Let $H_{\mathbb{K}_{\epsilon}}$ be a reproducing kernel Hilbert space (RKHS) with kernel $\mathbb{K}_{\epsilon}$. Then define the following RKHS-ball of radius $M$:
\begin{equation*}
        \mathcal{W}_M \coloneq \left\{ w \in \mathcal{H}_{\mathbb{K}_{\epsilon}}: \lVert w \rVert_{\mathcal{H}_{\mathbb{K}_{\epsilon}}} \leq M, w(x) \geq 0 \ \forall x \in \mathcal{X}, \int_{\mathcal{X}}w(x) dP(x) = 1 \right\}.
\end{equation*}
%
%
%
%\begin{assumption} \label{a3}
%    If the true minimum $w^* = \underset{w \in \mathcal{W}_M}{\text{argmin}}[\text{OT}_{\epsilon}(P_w, Q)]$, $w^* \in \mathcal{W}_M$.
%\end{assumption}
%
\subsection{Upper bound on excess risk (population case)}
Let us make transfer of the bound from Theorem \ref{th:final_result_fixed_design} to the population (random design) case.
\begin{theorem} \label{th:main}
    Denote $L(w) = \text{OT}_{\epsilon}(P_w, Q)$ and $w^* = \argmin_{w \in \mathcal{W}_M}[\text{OT}_{\epsilon}(P_w, Q)]$. Under Assumption \ref{a2},
    \begin{equation} \label{eq:main_th}
        \mathbb{E}_{P, Q}\left[ L(\widehat{w}^{(T)}) - L(w^*) \right] \leq \text{Optimization Error}(T) + \mathcal{O}_{M, C_{\max}, \epsilon}\left( \frac{1}{\sqrt{n}} \right) + \lambda \log(2M),
    \end{equation}
    where $\text{Optimization error}(T) = \log n\left( 1 + \frac{\lambda}{L - \lambda} \right)^{-T} \cdot L$.
\end{theorem}
\textbf{Remark. }Proof of Theorem \ref{th:main} is given in Appendix \ref{appendix:alt_proof_random_design}. The bound in Eq. (\ref{eq:main_th}) consists of three terms: the optimization error from the fixed-design problem in Section \ref{sec:fixed_design_problem}, the statistical error term $\mathcal{O}\left( 1/\sqrt{n} \right)$, and the bias term $\lambda \log(2M)$. There is the same trade-off between those three terms as we observed in the previous fixed-design case. Notice that to establish the result, we did not need Assumption \ref{a1}. Besides that, due to the fact that the function space is bounded by $M$, the bias term is bounded by $\lambda \log(2M)$, and not $\lambda \log(n)$, as it was in the fixed-design setting in Theorem \ref{th:final_result_fixed_design}.

\section{Experiments} \label{sec:experiments}

    In this section, we provide the basic experimental results on the real data.
    The idea of the experiment is to show that our WEOT method is capable of splitting the data mixture, and that additional KL-regularizer allows us to balance between the data mixture with uniform weights and sparse weight distribution.

   \subsection{Problem setup}
        Let $\left\{ X_i \right\}_{i \le n}$ be the embedded texts from the source dataset, and $\left\{ Y_{j} \right\}_{j \le m}$ be the embedded texts from the target dataset.
        To remind, formally, the problem we solve here is
        \begin{gather}
            \min_{w \in \Delta_n} \left[ \widehat{F}_\lambda(w) \equiv \text{OT}_{\epsilon}(\widehat{P}_w, \widehat{Q}_m) + \lambda \cdot \widehat{\text{KL}}(\widehat{P}_w, \widehat{P}_n) \right], \label{eq:main problem again} \\
            \text{OT}_{\epsilon}(\widehat{P}_{w}, \widehat{Q}_{m}) \equiv \min_{\pi \in \Pi\left(w, \frac{1}{m} \textbf{1}\right) } \left\langle C, \pi \right\rangle_F + \epsilon \sum_{i,j=1}^{n,m} \pi_{ij} \left( \log \pi_{ij} - 1 \right),\ \epsilon > 0. \label{eq:ot again}
        \end{gather}
        where 
        \begin{itemize}
            \item $\widehat{P}_w \equiv \sum_{i=1}^{n} w_i \delta_{X_i}$, $\widehat{Q}_m \equiv \sum_{j=1}^{m} \frac{1}{m} \delta_{Y_j}$, where $\delta_{X_i},\ \delta_{Y_j}$ are corresponding Dirac delta measures at single points $X_i$ and $Y_{j}$;

            \item $\Delta_N \equiv \{ w: w_i \geq 0, i=1,\ldots, n; \ \sum_{i=1}^n w_i = 1\}$;

            \item $\widehat{\text{KL}}(\widehat{P}_w, \widehat{P}_n) \equiv \sum_{i=1}^n w_i \log \left( \frac{w_i}{1/n} \right) = \sum_{i=1}^n w_i \log (n w_i)$;

            \item $\Pi\left(w, \frac{1}{m} \textbf{1}\right) \equiv \left\{ \pi \in \mathbb{R}^{n \times m} \mid \pi \geq 0, \ \pi \mathbf{1}_m = w, \ \pi^{\top}\mathbf{1}_n = \left( \frac{1}{m}, \ldots, \frac{1}{m} \right)  \right\}$.
        \end{itemize}
        Despite the fact that in theoretical part we used the same sizes of source and target, in our experiments they are different: $n$ and $m$, respectively.
        The only significant change it introduces is slight change of theoretical $\lambda$. 
        Instead of $\lambda \asymp \frac{1}{\sqrt{n} \log n}$ it becomes $\lambda \asymp \frac{1}{\sqrt{\min(n, m)} \log n}$.

        For this experiment, we use one source data mix and two different targets.
        We construct them in the following way.
        We take two different datasets: $A$ and $B$.
        We will call them \textit{initial datasets}.
        Firstly, from both of them we randomly sample $n/2$ texts and mix them to get the data mix of size $n$.
        We will use this mixture as source.
        Secondly, we sample $m$ texts from $A$ and $m$ texts from $B$.
        We will use these two datasets as separate targets.
        In this experiment, we show, that by assigning the uniform weights to all the texts in the source dataset and then performing our WEOT procedure for different target datasets, we can change the weight distribution in such way that texts from source get higher weights, if they are from the same initial dataset as texts from target and vice versa.

    \subsection{Datasets}
        We use Cosmopedia~\cite{benallal2024cosmopedia} as dataset $A$ and the LibreText part of~\cite{mirza2025chempile0} as dataset $B$.
        The first one is a general knowledge synthetic dataset, and the second one is a collection of open-source chemistry books.
        We've decided to choose such datasets for this experiment so that they differ enough for our method to be able to distinguish them, but still could have intersections in the embedding space.
        Before embedding, both datasets $A$ and $B$ go through preprocessing stage, where all the documents with less than 50 words are dropped, and exact duplicates are removed both within the datasets $A$ and $B$, and between each other. 
        The search of duplicates is performed using hashing of normalized texts.
        Additionally, the structural pages are deleted from LibreText using url of every document.

        In our experiments, we take $n = 10000$, and $m = 100$.
        We use Qwen3-Embedding-0.6B \cite{qwen3embedding}, wrapped in sentence-transformer library \cite{reimers-2019-sentence-bert} to embed every document.
        Every embedding is then L2-normalized, and every element of the cost matrix $C = \left\{ c(x_{i}, y_{j}) \right\}_{i,j=1}^{n, m}$ is computed as squared Euclidean distance, scaled into $[0, 1]$: 
        \begin{equation*}
            c(x_i, y_j) = \frac{1}{4} \left\| x_i - y_j \right\|^{2}_{2} = \frac{1}{2} (1 - \cos(x_i, y_j)).
        \end{equation*}

    \subsection{Optimizers}
        The optimal transport problem \eqref{eq:ot again} is solved using POT library \cite{flamary2021pot}.
        The main problem \eqref{eq:main problem again} is solved via Mirror-Descent with stepsize $\eta = 1$.
        The outer optimization cycle stops if the number of iterations exceeds 500 or the relative objective change is less then $10^{-5}$ for two subsequent iterations.

    \subsection{Additional technical details}
        % In our experiment, the sizes of source and target are different: $n$ and $m$. 
        % Therefore, the theoretical value of lambda $\lambda \asymp \frac{1}{\sqrt{n} \log n}$ becomes $\lambda \asymp \frac{1}{\sqrt{\min(n, m)} \log n}$.
        Since $\lambda$ is defined up to a constant, we use $\lambda \equiv \lambda_0 \frac{1}{\sqrt{\min(n, m)} \log n}$, where $\lambda_0$ is a hyperparameter we choose using grid search.
        The value of $\epsilon$ by default is chosen $\epsilon = 0.1$, since this is the value, usually chosen in the entropic optimal transport literature.

        To make the solution invariant to the scale of the cost, we multiply $\epsilon$ and $\lambda$ by $\kappa = median(C)$, which is the same as division of $C$ by $\kappa$:
        \begin{align*}
            \min_{\pi \in \Pi\left(w, \frac{1}{m} \textbf{1}\right) } \left\langle \frac{C}{\kappa}, \pi \right\rangle_F + \epsilon \sum_{i,j=1}^{n,m} \pi_{ij} (\log \pi_{ij} - 1)
            &= \frac{1}{\kappa} \min_{\pi \in \Pi\left(w, \frac{1}{m} \textbf{1}\right) } \left\langle C, \pi \right\rangle_F + \kappa\epsilon \sum_{i,j=1}^{n,m} \pi_{ij} (\log \pi_{ij} - 1)\\
            &\overset{\eqref{eq:ot again}}{=} \frac{1}{\kappa}\text{OT}_{\kappa\epsilon}(\widehat{P}_{w}, \widehat{Q}_{m}),
        \end{align*}
        and the main problem \eqref{eq:main problem again} then looks like
        \begin{align*}
            \min_{w \in \Delta_n} \left[ \frac{1}{\kappa} \text{OT}_{\kappa\epsilon}(\widehat{P}_w, \widehat{Q}_m) + \lambda \cdot \widehat{\text{KL}}(\widehat{P}_w, \widehat{P}_n) \right]
            = \frac{1}{\kappa}\min_{w \in \Delta_n} \left[\text{OT}_{\kappa\epsilon}(\widehat{P}_w, \widehat{Q}_m) + \kappa\lambda \cdot \widehat{\text{KL}}(\widehat{P}_w, \widehat{P}_n) \right],
        \end{align*}
        which, obviously, does not change the minimizer $w^{*}$.
        Since $\operatorname{median}(sC) = s \operatorname{median}(C)$ for every $s > 0$, the normalized cost $C/\kappa$, and hence $w^{*}$, does not change when $C$ is replaced by $sC$.

    \subsection{Baselines}\label{sec:exp:baselines}
        We compare WEOT with two classical importance-weighting methods, a direct density-ratio estimator and a moment-matching method, and with two reference weightings. 
        Every method returns a vector of weights $w \in \Delta_n$ on the same source sample, computed from the same embeddings; none of them uses the dataset labels $A$ and $B$.
        Throughout, $k_\sigma(x, x') = \exp\left(-\|x - x'\|_2^2 / (2\sigma^2)\right)$ denotes the Gaussian kernel, and $\sigma_{\mathrm{med}}$ the median heuristic for its bandwidth: the median Euclidean distance between distinct points of the pooled sample $\{X_i\}_{i \le n} \cup \{Y_j\}_{j \le m}$~\cite{JMLR:v13:gretton12a}.

        \begin{description}
            \item[Uniform weights.] 
            $w = \frac{1}{n}\mathbf{1}$: the source as it is, the reference every method is compared against.

            \item[WEOT with $\lambda = 0$.] 
            Problem~\eqref{eq:main problem again} without the KL term, solved by the same mirror-descent procedure. 
            It shows the effect of the KL regularization separately from that of the transport term.

            \item[KLIEP~\cite{sugiyama2007direct}.]
            The density ratio $r = dQ/dP$ is modelled as a non-negative combination of Gaussian bumps centred at $b = 100$ points $c_1, \ldots, c_b$ drawn from the target sample,
            \begin{equation*}
                \widehat r(x) = \sum_{l=1}^{b} \alpha_l\, k_\sigma(x, c_l), \qquad \alpha \ge 0 .
            \end{equation*}
            The coefficients maximize the log-likelihood of the target sample under the constraint that $\widehat r \, dP$ is a probability measure,
            \begin{equation*}
                \max_{\alpha \ge 0}\ \frac{1}{m} \sum_{j=1}^{m} \log \widehat r(Y_j)
                \quad \text{s.t.} \quad \frac{1}{n} \sum_{i=1}^{n} \widehat r(X_i) = 1,
            \end{equation*}
            which is equivalent to minimizing $\mathrm{KL}(Q , \widehat r P)$. The bandwidth is chosen from $\sigma \in \{0.125, 0.25, 0.5, 1, 2, 4\} \cdot \sigma_{\mathrm{med}}$ by $5$-fold likelihood cross-validation over the target sample. Each fold is scored only on
            held-out points that are not centres, since $k_\sigma(c_l, c_l) = 1$ for every $\sigma$ and scoring the centres favours the smallest bandwidth. 
            Unlike the projected-gradient scheme of the original paper, we solve this convex program exactly with CVXPY~\cite{diamond2016cvxpy,agrawal2018rewriting}. 
            The weights are $w_i = \widehat r(X_i) / \sum_{k=1}^{N} \widehat r(X_k)$.

            \item[Kernel mean matching (KMM)~\cite{huang2006correcting, gretton2009covariate}.] 
            The weights minimize the maximum mean discrepancy between the reweighted source and the target,
            \begin{equation*}
                \min_{w \in \Delta_n}\ \mathrm{MMD}^2_{k_\sigma}\left(\widehat P_w, \widehat Q_m\right)
                = \min_{w \in \Delta_n}\ \left[ w^\top K_{XX} w - \frac{2}{m}\, w^\top K_{XY} \mathbf{1}_m \right] + \mathrm{const},
            \end{equation*}
            where $(K_{XX})_{ik} = k_\sigma(X_i, X_k)$, $(K_{XY})_{ij} = k_\sigma(X_i, Y_j)$ and $\sigma = \sigma_{\mathrm{med}}$. 
            The approximate normalization constraint of the original formulation is replaced by the exact constraint $w \in \Delta_n$, and no upper bound on the individual weights is imposed. The quadratic program is solved with CVXPY.
        \end{description}

    \subsection{Results}
        \subsubsection{Mirror Descent Behavior}
\begin{figure}[th!]
                \centering
                \begin{subfigure}{\textwidth}
                    \centering
                    \includegraphics[width=\textwidth]{pics/F_learning_curves_a.png}
                    \caption{Target A}
                \end{subfigure}
                \begin{subfigure}{\textwidth}
                    \centering
                    \includegraphics[width=\textwidth]{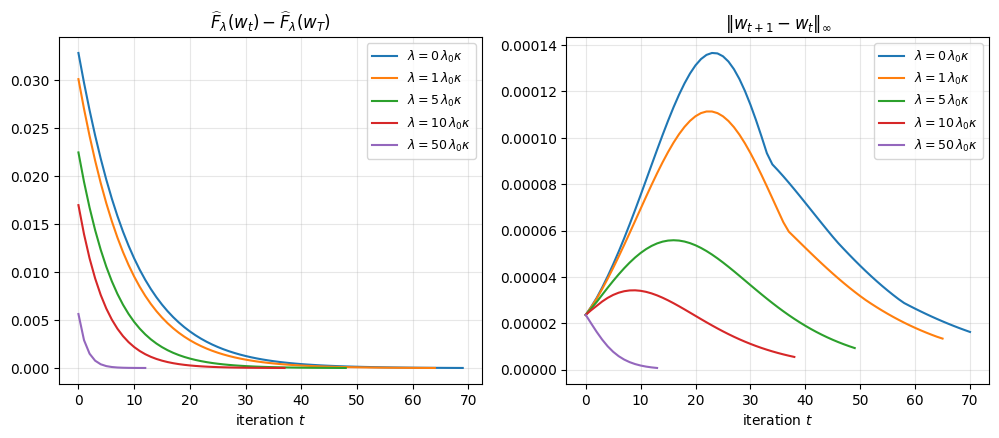}
                \caption{Target B}
                \end{subfigure}
                \caption{$\widehat{F}_{\lambda}(w)$ error for different lambdas on different targets on every iteration of Mirror Descent.}
                \label{fig:md behavior for F}
            \end{figure}

\begin{figure}[th!]
                \centering
                \begin{subfigure}{0.47\textwidth}
                    \centering
                    \includegraphics[width=\linewidth]{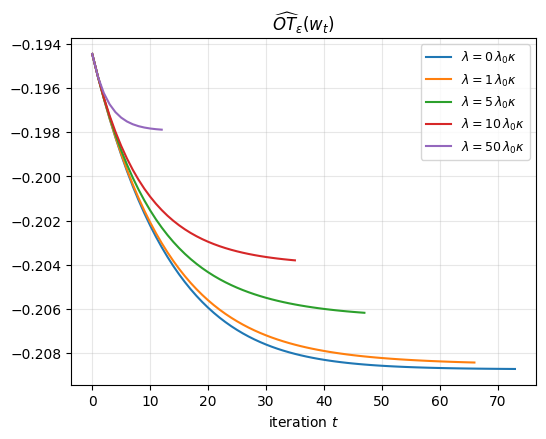}
                    \caption{Target A}
                \end{subfigure}
                \begin{subfigure}{0.47\textwidth}
                    \centering
                    \includegraphics[width=\linewidth]{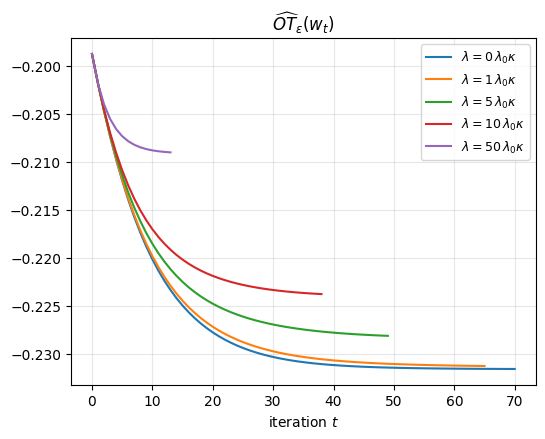}
                    \caption{Target B}
                \end{subfigure}
                \caption{$\widehat{\text{OT}}_{\epsilon}(w)$ value for different lambdas on different targets on every iteration of Mirror Descent.}
                \label{fig:md behavior for OT}
            \end{figure}

            First of all, we provide the results of the behavior of Mirror Descent for different $\lambda$ and different target datasets in Figure~\ref{fig:md behavior for F}.
            Since $\widehat{F}_{\lambda}(w)$ is $\lambda$-relatively-strongly convex \eqref{eq:main problem again}, we see that with decrease of $\lambda$ the convergence the method becomes worse.
            However, with increase of $\lambda$ the KL-divergence term starts majorizing the optimal transport functional, which can be seen in Figure \ref{fig:md behavior for OT}.
            We intentionally plot here the value of $\widehat{OT}_{\epsilon}(w)$ instead its error so it could be seen that there is a tradeoff between regularizer and optimal transport functional in \eqref{eq:main problem again}.

        \subsubsection{Weights distribution}
            Then, we look at weights distribution and compare it to the baselines from the Section \ref{sec:exp:baselines}.
            \begin{figure}[th!]
                \centering
                \begin{subfigure}{0.32\textwidth}
                    \centering
                    \includegraphics[width=\linewidth]{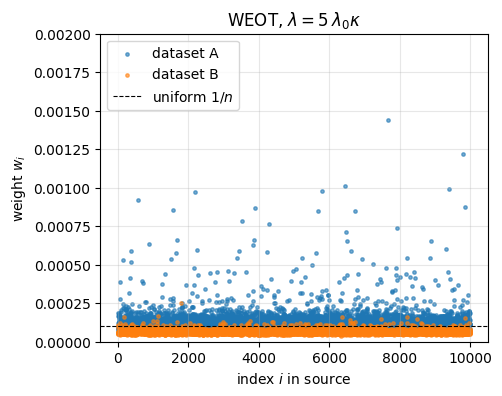}
                    \caption{}
                    \label{fig:scatter for A:weot 5}
                \end{subfigure}
                \begin{subfigure}{0.32\textwidth}
                    \centering
                    \includegraphics[width=\linewidth]{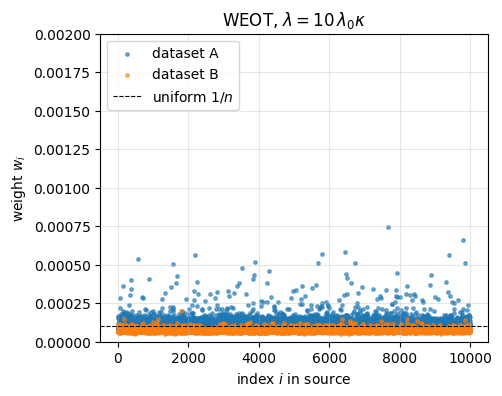}
                    \caption{}
                    \label{fig:scatter for A:weot 10}
                \end{subfigure}
                \begin{subfigure}{0.32\textwidth}
                    \centering
                    \includegraphics[width=\linewidth]{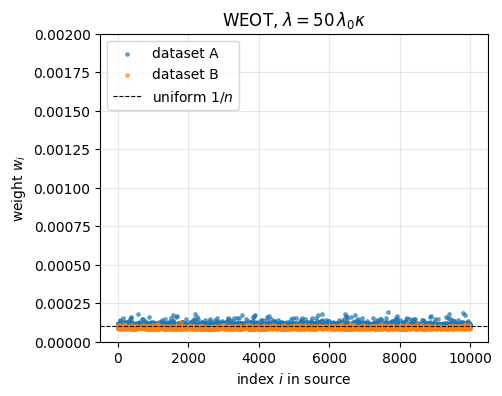}
                    \caption{}
                    \label{fig:scatter for A:weot 50}
                \end{subfigure}
                \vspace{1em}
                \begin{subfigure}{0.32\textwidth}
                    \centering
                    \includegraphics[width=\linewidth]{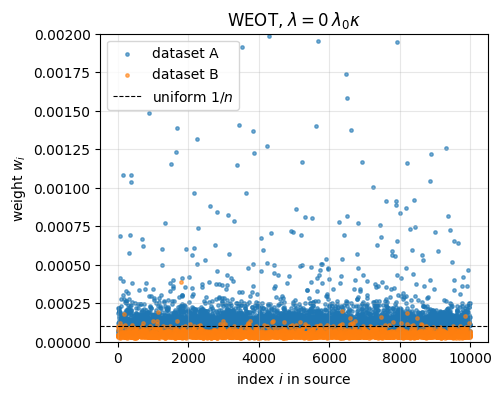}
                    \caption{}
                    \label{fig:scatter for A:weot 0}
                \end{subfigure}
                \begin{subfigure}{0.32\textwidth}
                    \centering
                    \includegraphics[width=\linewidth]{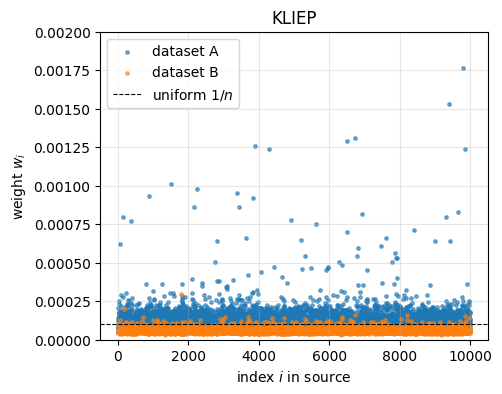}
                    \caption{}
                    \label{fig:scatter for A:kliep}
                \end{subfigure}
                \begin{subfigure}{0.32\textwidth}
                    \centering
                    \includegraphics[width=\linewidth]{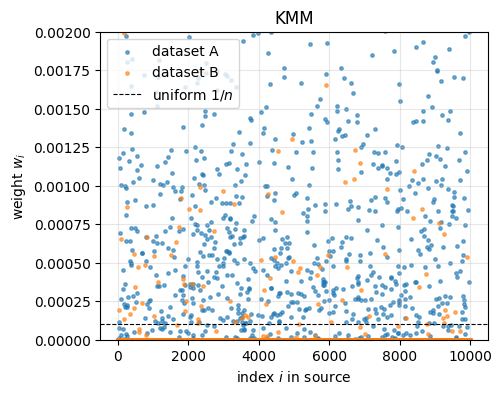}
                    \caption{}
                    \label{fig:scatter for A:kmm}
                \end{subfigure}
                \caption{Weights of every source element, color-coded by its belonging to different initial datasets. The black horizontal line means uniform distribution of weights. Target A.}
                \label{fig:scatter for A}
            \end{figure}
            \begin{figure}[th!]
                \centering
                \begin{subfigure}{0.32\textwidth}
                    \centering
                    \includegraphics[width=\linewidth]{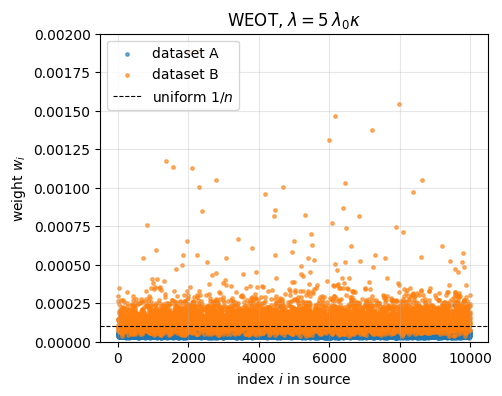}
                    \caption{}
                    \label{fig:scatter for B:weot 5}
                \end{subfigure}
                \begin{subfigure}{0.32\textwidth}
                    \centering
                    \includegraphics[width=\linewidth]{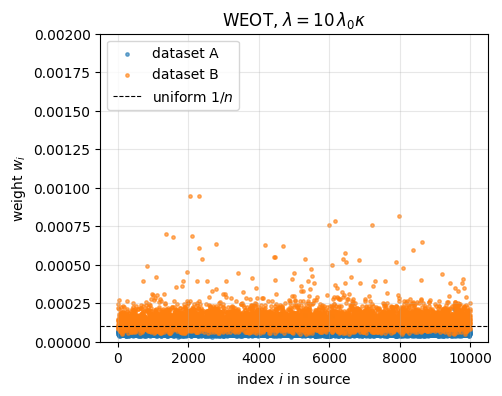}
                    \caption{}
                    \label{fig:scatter for B:weot 10}
                \end{subfigure}
                \begin{subfigure}{0.32\textwidth}
                    \centering
                    \includegraphics[width=\linewidth]{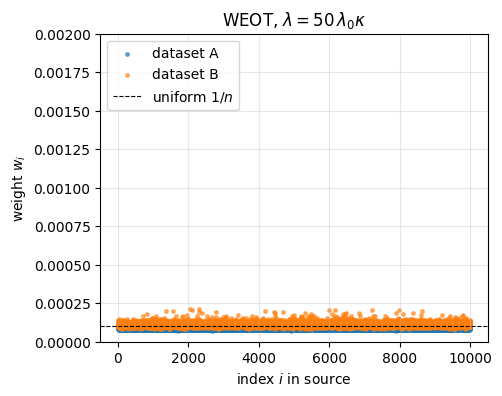}
                    \caption{}
                    \label{fig:scatter for B:weot 50}
                \end{subfigure}
                \vspace{1em}
                \begin{subfigure}{0.32\textwidth}
                    \centering
                    \includegraphics[width=\linewidth]{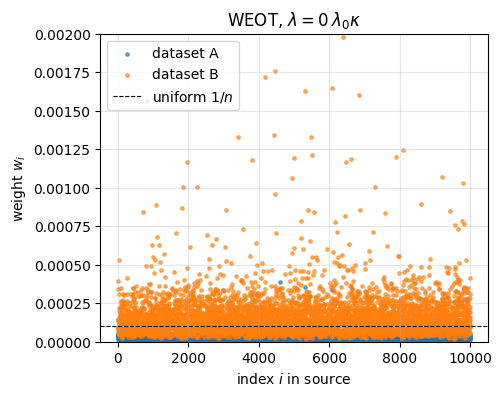}
                    \caption{}
                    \label{fig:scatter for B:weot 0}
                \end{subfigure}
                \begin{subfigure}{0.32\textwidth}
                    \centering
                    \includegraphics[width=\linewidth]{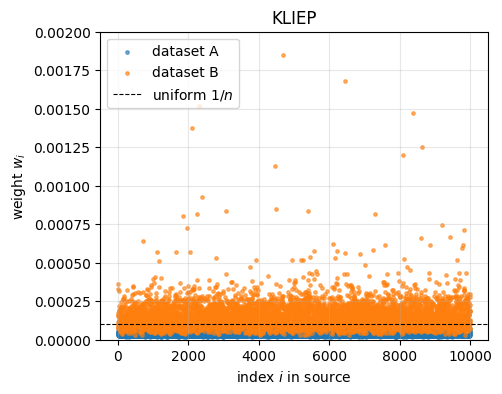}
                    \caption{}
                    \label{fig:scatter for B:kliep}
                \end{subfigure}
                \begin{subfigure}{0.32\textwidth}
                    \centering
                    \includegraphics[width=\linewidth]{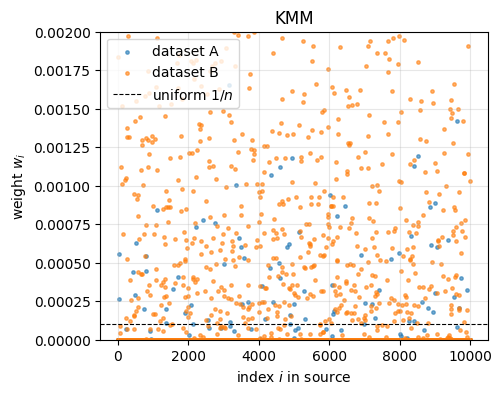}
                    \caption{}
                    \label{fig:scatter for B:kmm}
                \end{subfigure}
                \caption{Weights of every source element, color-coded by its belonging to different initial datasets. The black horizontal line means uniform distribution of weights. Target B.}
                \label{fig:scatter for B}
            \end{figure}
            In Figures \ref{fig:scatter for A} and \ref{fig:scatter for B} we show the distribution of weights, color-coded by its belonging to initial datasets ($A$ or $B$) for different targets.
            On every figure the distribution is compared to the uniform one, for which we use black dotted line.
            The $y$ limits are chosen in the limits $(0, 0.002)$, and not all the points are shown, because in most of the methods there are outliers with rather high weights, that make the comparison less clear.
            Additionally, you can see, that in Figure \ref{fig:scatter for B} the blue points are close to zero, than the orange points in Figure \ref{fig:scatter for A}.
            The reason for this is that the dataset $B$ (LibreText) is chemistry books and the dataset $A$ (cosmopedia) is general knowledge, which can have some chemistry documents.
            Thus, a lot of documents from $B$ can be closer to $A$, but not the opposite.

            As we can see from the pictures with different $\lambda$, the closer its value to zero, the more sparse the weight distribution becomes. 
            Objects, belonging to the initial dataset, different from target get weights closer to zero, and the opposite for the objects, belonging to the same initial dataset as target.
            On the contrary, the bigger $\lambda$, the more KL-regularizer majorizes optimal transport functional in \eqref{eq:main problem again}, and the closer the distribution becomes to uniform.
            If we connect this observation to the one we had earlier, when we discussed Figures \ref{fig:md behavior for F} and \ref{fig:md behavior for OT}, we conclude that $\lambda$ acts like the additional degree of freedom: it allows us to control the tradeoff between ``uniformity'' and sparseness of the resulting weights.
            This supports the initial idea of introduction of such regularizer.

            Next, if we look at KLIEP: Figures \ref{fig:scatter for A:kliep}, \ref{fig:scatter for B:kliep}; we can see that KLIEP gives almost the same results as $\lambda=0$ in Figures \ref{fig:scatter for A:weot 0}, \ref{fig:scatter for B:weot 0}.
            Weights become very sparse and objects from the initial dataset, that is different from the target one, become very close to zero.
            KMM in Figures \ref{fig:scatter for A:kmm}, \ref{fig:scatter for B:kmm} shows not very good results: some of the objects from the same initial dataset as target get zero weights, while some of the objects from different dataset get weights much higher than zero.
            Overall, this result again supports our main claim that our method is much more flexible due to its composite structure: OT factor, that extracts from source the points, that are close to the target; and KL-factor, that allows us to control the sparsity of the resulting distribution and prevents overfitting, which we show in the next section.

        \subsubsection{Held-out test results}
            Finally, we show the results on held-out test samples.
            To perform this experiment, we exclude train documents from both $A$ and $B$, and draw $R = 10$ independent test resamples from the target corpus, each containing three disjoint test sets of sizes $N \in \{100, 500, 900\}$. 
            In particular, the smaller test sets are not nested in the larger ones. Different resamples may share documents with each other but never with the training data.
            \begin{figure}[th!]
                \centering
                \begin{subfigure}{0.47\textwidth}
                    \centering
                    \includegraphics[width=\linewidth]{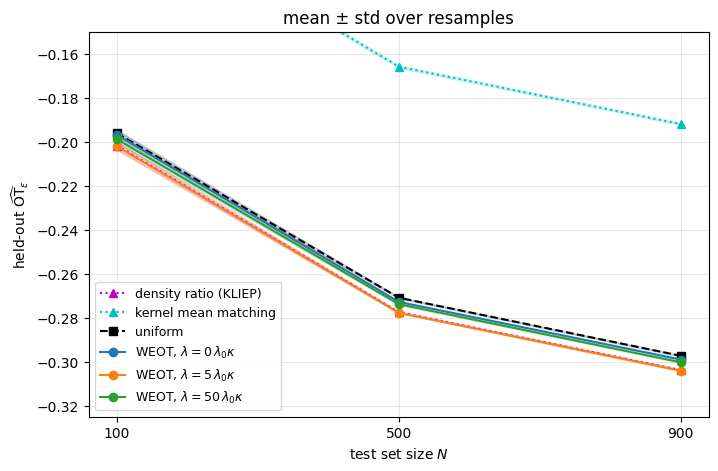}
                    \caption{Target A}
                \end{subfigure}
                \begin{subfigure}{0.47\textwidth}
                    \centering
                    \includegraphics[width=\linewidth]{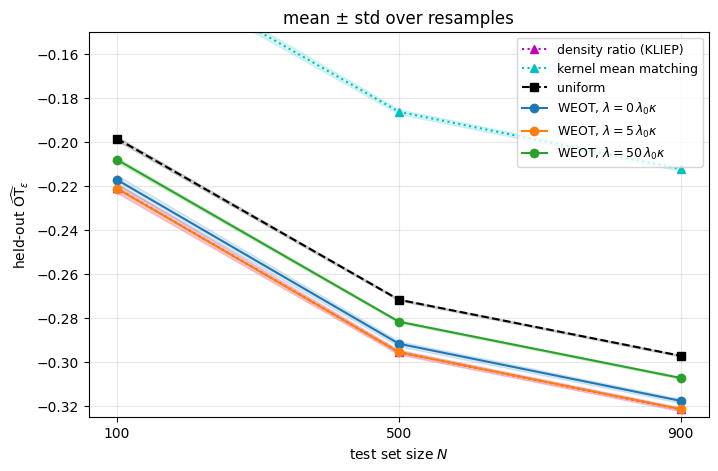}
                    \caption{Target B}
                \end{subfigure}
                \caption{Held-out test $\widehat{OT}_{\epsilon}$ of the methods with different $\lambda$ and the baselines}
                \label{fig:test experiments}
            \end{figure}
            The results are shown in Figure \ref{fig:test experiments}.
            We cut the KMM method, because its performance is much worse than the other methods and makes the picture less clear.

            Since the target set was only $100$, and source set -- $10000$, we can see, that the WEOT with $\lambda=0$ has overfited on the train data.
            Its test performance is worse, than the one with $\lambda=5$ for all the test sets.
            On the contrary, WEOT with $\lambda=50$ has worse results than any of WEOT method due to too big regularizer parameter.
            KLIEP is a good baseline for this experiment, but it lacks the flexibility of our method, that we showed in the previous Section.

\section{Conclusion}
In this paper, we described the Weighted Entropic Optimal Transport (WEOT) framework. To get the weights in the framework, we proposed using Mirror Descent iterative algorithm (see Eq. (\ref{eq:md-closed-form})). In Lemma \ref{lemma:optimization_error_kl_md}, this iterative algorithm is proven to have global linear convergence rate. In Theorem \ref{th:final_result_fixed_design}, we demonstrate that under the fixed design assumption on the source data $\{ X_i \}_{i \leq n}$, the excess risk of the proposed iterative method is bounded by a $\mathcal{O}\left( 1/\sqrt{n} \right)$. It means that one can avoid the so-called curse of dimensionality. In addition to that, this bound can be transferred to the random design case (see Theorem \ref{th:main}). Theoretical results are confirmed empirically: WEOT with the proper choice of hyperparameters $T$ and $\lambda$ (see Corollary \ref{main_corollary_fixed_design}) perform favorably in comparison with the methods based on KL-divergence minimization and kernel mean matching.

There are various open questions that could be tackled after our results.
KL regularization enforces strict interiority ($\widehat{w}_i^* > 0$ for all $i$), preventing exact zeroing of irrelevant or noisy source samples. Replacing $\widehat{\mathrm{KL}}$ with $\chi^2$-divergence yields sparse solutions and would be considered as a future direction. Extending WEOT from bounded CND costs to unbounded costs (e.g., quadratic cost on $\mathbb{R}^d$ under sub-Gaussian $P, Q$) can be an option for future research.
\printbibliography

\newpage

\section*{Appendix}

\section{Proof of relative smoothness of $\text{OT}_{\epsilon}(\widehat{P}_w, \widehat{Q}_n)$}

\begin{tcolorbox}
\begin{lemma} \label{lemma:pi_matrix_equality}
    
    \begin{equation}
        \pi_{ij} = \exp \left( \frac{f_i + g_j - C_{ij}}{\epsilon} \right) \ \text{ for all } \ i, j = 1, \ldots, n.
    \end{equation}
   
\end{lemma}
 \end{tcolorbox}
\begin{proof}
We construct the Lagrangian by introducing the dual vectors $f \in \mathbb{R}^n$ and $g \in \mathbb{R}^n$ to enforce these constraints, i.e. $\sum_j \pi_{ij} = w_i$ for all $i$ and $\sum_i \pi_{ij} = q_j$ for all $j$:
\begin{equation*}
    \mathcal{L}(\pi, f, g) = \sum_{i,j} \pi_{ij} C_{ij} + \epsilon \sum_{i,j} \pi_{ij}(\log \pi_{ij} - 1) - \sum_i f_i \left( \sum_j \pi_{ij} - w_i \right) - \sum_j g_j \left( \sum_i \pi_{ij} - q_j \right).
\end{equation*}
To find the minimum, we take the partial derivative of the Lagrangian with respect to a single element $\pi_{ij}$ and set it to zero:
\begin{equation*}
    \frac{\partial \mathcal{L}}{\partial \pi_{ij}} = C_{ij} + \epsilon \log \pi_{ij} - f_i - g_j = 0.    
\end{equation*}
It yields
\begin{equation*}
    \epsilon \log \pi_{ij} = f_i + g_j - C_{ij},  
\end{equation*}
and
\begin{equation*}
    \pi_{ij} = \exp\left(\frac{f_i + g_j - C_{ij}}{\epsilon}\right).    
\end{equation*}
\end{proof}

\begin{tcolorbox}
\begin{lemma} \label{lemma:derivative_of_optimal_transport}
    \begin{equation*}
        \nabla \text{OT}_{\epsilon}(\widehat{P}_w, \widehat{Q}_n) = \left( f^*(w), g^*(w) \right)^{\top}.
    \end{equation*}
\end{lemma}
    
\end{tcolorbox}
\begin{proof}
    The unconstrained dual problem of Entropic Optimal Transport is:
    \begin{equation}
    OT_\epsilon(P, Q) = \max_{f \in \mathbb{R}^n, g \in \mathbb{R}^n} \left\{ \langle f, P \rangle + \langle g, Q \rangle - \epsilon \sum_{i=1}^n \sum_{j=1}^n \exp\left(\frac{f_i + g_j - C_{ij}}{\epsilon}\right) \right\}.    
    \end{equation}
    For any fixed $f$, the objective is strictly concave with respect to $g$. We can find the exact optimal $g^*(f)$ by taking the partial derivative with respect to $g_j$ and setting it to zero:
    \begin{align*}
     \frac{\partial}{\partial g_j} &= Q_j - \sum_{i=1}^n \exp\left(\frac{f_i + g_j - C_{ij}}{\epsilon}\right) = 0, \\
    \Longleftrightarrow &\exp\left(\frac{g_j}{\epsilon}\right) \sum_{i=1}^n \exp\left(\frac{f_i - C_{ij}}{\epsilon}\right) = Q_j, \\
    \Longleftrightarrow g^*_j(f) &= \epsilon \log Q_j - \epsilon \log \sum_{i=1}^n \exp\left(\frac{f_i - C_{ij}}{\epsilon}\right).
    \end{align*}
    Now, substitute $g^*(f)$ back into the original dual objective. Notice that the exponential penalty term collapses to exactly $\epsilon$ (because $P$ and $Q$ sum to 1):
    \begin{equation*}
        \epsilon \sum_{j=1}^n \exp\left(\frac{g^*_j}{\epsilon}\right) \sum_{i=1}^n \exp\left(\frac{f_i - C_{ij}}{\epsilon}\right) = \epsilon \sum_{j=1}^n Q_j = \epsilon.
    \end{equation*}
    The dual problem reduces to an optimization over $f$ alone:
    \begin{equation} \label{eq:legendre_fenchel}
        OT_\epsilon(P, Q) = \max_{f \in \mathbb{R}^n} \left\{ \langle f, P \rangle - E_Q(f) \right\} - \epsilon,
    \end{equation}
    where the isolated dual function $E_Q(f)$ is
    \begin{equation*}
        E_Q(f) = \epsilon \sum_{j=1}^n Q_j \log \left( \sum_{i=1}^n \exp\left(\frac{f_i - C_{ij}}{\epsilon}\right) \right) - \epsilon H(Q),
    \end{equation*}
    and $H(Q) = \sum_j Q_j \log Q_j$ is the negative entropy.

    In Eq. (\ref{eq:legendre_fenchel}), there is the exact definition of the Legendre-Fenchel Transform, i.e. by definition, for any function $E$, its Fenchel conjugate $E^*$ evaluated at $P$ is:
    \begin{equation*}
        E^*(P) = \sup_{f} \{ \langle f, P \rangle - E(f) \}.    
    \end{equation*}
    Therefore, we have rigorously proven that the optimal transport loss is exactly the Fenchel conjugate of $E_Q(f)$ minus $\epsilon$, i.e.
    \begin{equation} \label{eq:optimal_transport_conjugate}
        OT_\epsilon(P, Q) = E_Q^*(P) - \epsilon.
    \end{equation}
    Now we restrict the domain of $f$ to the subspace orthogonal to the translation vector:
    \begin{equation*}
        \mathcal{V} = \left\{ f \in \mathbb{R}^n \mid \sum_{i=1}^n f_i = 0 \right\}.
    \end{equation*}
    Notice that on $\mathcal{V}$, $E_Q(f)$ is a closed and strictly convex function. Let
    \begin{equation}
        f^* = \arg\max_{f \in \mathcal{V}} \{ \langle f, P \rangle - E_Q(f) \}.    
    \end{equation}
    First, we will prove that $f^* $ is unique. Let us look at the function we are trying to maximize:
    \begin{equation*}
        \Phi_P(f) = \langle f, P \rangle - E_Q(f). 
    \end{equation*}
    The first term, $\langle f, P \rangle$, is a linear function, and the second term, $E_Q(f)$, is strictly convex on $\mathcal{V}$, thus the resulting function $\Phi_P(f)$ is strictly concave. Therefore, since a strictly concave function on a convex set (and a linear subspace $\mathcal{V}$ is convex) can have at most one global maximum, $f^*$ is unique. Furthermore, because $\Phi_P(f)$ goes to $-\infty$ as $\Vert{}f\Vert{} \to \infty$ inside $\mathcal{V}$, the maximum is guaranteed to exist. Since it exists and there can be at most one, $f^*$ is strictly unique, i.e.
    \begin{equation}
        \arg\max_{f \in \mathcal{V}} \left\{ \langle f, P \rangle - E_Q(f) \right\} = \{ f^* \}.
    \end{equation}
    By \cite[Theorem 23.5]{rockafellar1997convex}, we substitute our set of optimizers $\{ f^* \}$ directly into the definition of the subdifferential:
    \begin{equation} \label{eq:subgradient_of_conjugate}
        \partial E_Q^*(P) = \{ f^* \}.
    \end{equation}
    \cite[Theorem 25.1]{rockafellar1997convex} states that if a convex function $\widetilde{f}$ has a unique subgradient at $x$, then $\widetilde{f}$ is differentiable at $x$. We take $\widetilde{f} = E_{Q}^*(P)$ and $x=P$. Because we proved that $E_Q^*(P)$ has a unique subgradient (the single vector $f^*$), the condition for the statement is satisfied, i.e. $E_Q^*(P)$ is differentiable at $P$.

    In addition to that, \cite[Theorem 25.1]{rockafellar1997convex} states that if a convex function $\widetilde{f}$ is differentiable at $x$, then $\nabla \widetilde{f}(x)$ is the unique subgradient of $\widetilde{f}$ at $x$. Since the function $E_Q^*(P)$ is differentiable, the unique subgradient from Eq. (\ref{eq:subgradient_of_conjugate}) is the standard gradient. Therefore,
    \begin{equation}
        \nabla_P E_Q^*(P) = f^*.
    \end{equation}
    Eq. (\ref{eq:optimal_transport_conjugate}) ends the proof.

\end{proof}

\begin{tcolorbox}

\begin{lemma} \label{lemma:nabla_of_ot_epsilon}
    \begin{equation*}
        \nabla^2 \text{OT}_{\epsilon}(\widehat{P}_w, \widehat{Q}_n) = \epsilon D_{w}^{-1/2}(I - A A^{\top})^{\dagger}D_{w}^{-1/2},
    \end{equation*}
    where $D_{w} = \text{diag}(w)$ and $A = D_{w}^{-1/2}\pi D_{q}^{-1/2}$.
\end{lemma}
\end{tcolorbox}
\begin{proof}
    By Lemma \ref{lemma:derivative_of_optimal_transport}, the gradient of $\text{OT}_{\epsilon}(\widehat{P}_w, \widehat{Q}_n)$ w.r.t. the source weights $w$ is exactly the optimal source dual potential evaluated at $w$, i.e.
    \begin{equation*}
        \nabla \text{OT}_{\epsilon}(\widehat{P}_w, \widehat{Q}_n) = f^* (w).
    \end{equation*}
    Thus, 
    \begin{equation*}
        \nabla^2 \text{OT}_{\epsilon}(\widehat{P}_w, \widehat{Q}_n) = \frac{\partial f^*}{\partial w}.
    \end{equation*}
    By Lemma \ref{lemma:pi_matrix_equality}, the optimal dual potentials $(f, g)$ and the optimal discrete transport matrix $\pi \in \mathbb{R}^{n \times n}$ must perfectly satisfy the KKT stationarity conditions:
    \begin{equation*}
    \pi_{ij} = \exp\left(\frac{f_i + g_j - C_{ij}}{\epsilon}\right).
    \end{equation*}
    such that the constraints are 
     \begin{itemize}
         \item $\sum_{i=1}^n \pi_{ij}=q_j =  \frac{1}{n}$,
         \item $\sum_{j=1}^n \pi_{ij}=w_i$.
     \end{itemize}
     The probability simplex $\Delta_n$ is defined by the affine equality constraint $\mathbf{1}^\top w = 1$.  If one is optimizing on the simplex, any valid step one takes must remain on the simplex. Therefore, the new point $w + dw$ must also satisfy the exact same equality constraint, which leads to $1 + \mathbf{1}^\top dw = 1 \implies \mathbf{1}^\top dw = 0$. Thus, we perturb the source weights by an infinitesimal vector $dw \in T_w \Delta_n$. By applying the chain rule to $\pi_{ij}$:
     \begin{equation*}
     d\pi_{ij} = \frac{\partial \pi_{ij}}{\partial f_i} df_i + \frac{\partial \pi_{ij}}{\partial g_j} dg_j = \pi_{ij} \frac{df_i + dg_j}{\epsilon}.
     \end{equation*}
     Since the target distribution $q$ is fixed, its differential is exactly zero, i.e. from the first constraint,
     \begin{equation*}
         \sum_{i=1}^n d\pi_{ij} = 0.
     \end{equation*}
     Thus,
     \begin{equation*}
        \sum_{i=1}^n \pi_{ij} \frac{df_i + dg_j}{\epsilon} = 0 \implies \sum_{i=1}^n \pi_{ij} df_i + \left( \sum_{i=1}^n \pi_{ij} \right) dg_j = 0.    
     \end{equation*}
     Because the original constraint dictates $\sum_i \pi_{ij} = q_j$, we substitute $q_j$:
     \begin{equation*}
        \sum_{i=1}^n \pi_{ij} df_i + q_j dg_j = 0.    
     \end{equation*}
     Denote $D_q = \text{diag}(q)$, then
     \begin{equation*}
        \pi^\top df + D_q dg = 0 \implies dg = -D_q^{-1} \pi^\top df.    
     \end{equation*}
     By second constraint,
     \begin{equation*}
         \sum_{j=1}^n d\pi_{ij} = dw_i.
     \end{equation*}
     Thus,
     \begin{equation*}
         \sum_{j=1}^n \pi_{ij} \frac{df_i + dg_j}{\epsilon} = dw_i \implies \left( \sum_{j=1}^n \pi_{ij} \right) df_i + \sum_{j=1}^n \pi_{ij} dg_j = \epsilon dw_i.
     \end{equation*}
     Substitute the original constraint $\sum_j \pi_{ij} = w_i$:
     \begin{equation*}
     w_i df_i + \sum_{j=1}^n \pi_{ij} dg_j = \epsilon dw_i.    
     \end{equation*}
     Denote $D_w = \text{diag}(w)$. In matrix notation, this becomes
     \begin{equation} \label{eq:differential_equation}
         D_w df + \pi dg = \epsilon dw.
     \end{equation}
     We substitute the vector $dg$ from the target differential into the source differential to eliminate the target variables:
     \begin{equation*}
     \underbrace{(D_w - \pi D_q^{-1} \pi^\top)}_{M} df = \epsilon dw.    
     \end{equation*}
     Notice that since $w \in \text{int}(\Delta_n)$, 
     \begin{equation*}
         M = D_{w}^{1/2}\left(I - D_{w}^{-1/2}\pi D_{q}^{-1}\pi^{\top}D_{w}^{-1/2}\right)D_{w}^{1/2}.
     \end{equation*}
     Let us denote $A = D_{w}^{-1/2}\pi D_{q}^{-1/2}$, then
     \begin{equation*}
         A A^{\top} =  (D_w^{-1/2} \pi D_q^{-1/2}) (D_q^{-1/2} \pi^\top D_w^{-1/2}) = D_w^{-1/2} \pi D_q^{-1} \pi^\top D_w^{-1/2}.
     \end{equation*}
     Substitute this into $M$:
     \begin{equation*}
         M = D_w^{1/2} (I - A A^\top) D_w^{1/2}.
     \end{equation*}
     Therefore, Eq. (\ref{eq:differential_equation}) becomes
     \begin{equation} \label{eq:modified_differential_equation}
         D_w^{1/2} (I - A A^\top) D_w^{1/2} df = \epsilon dw.
     \end{equation}
     We know the optimal dual potential $f^*$ is shift-invariant ($f^* + c\mathbf{1}, \ c \in \mathbb{R}$), which means $M$ has a strictly one-dimensional null space spanned by the vector $\mathbf{1}$. Because $M$ is not full-rank, we must use the Moore-Penrose pseudo-inverse, i.e. $M^{\dagger}$. We propose the solution to Eq. (\ref{eq:modified_differential_equation}) as
     \begin{equation}
         df = \epsilon D_w^{-1/2} (I - A A^\top)^\dagger D_w^{-1/2} dw.
     \end{equation}
     Let us check that the solution is correct. Let $S = I - A A^\top$. The equation we are solving is $D_w^{1/2} S D_w^{1/2} df = \epsilon dw$. Multiply the left-hand side by our proposed $df$:
     \begin{equation*}
         D_w^{1/2} S D_w^{1/2} \left[ \epsilon D_w^{-1/2} S^\dagger D_w^{-1/2} dw \right] = \epsilon D_w^{1/2} S S^\dagger D_w^{-1/2} dw.
     \end{equation*}
     The matrix $S S^\dagger$ is the exact orthogonal projection onto the range space of $S$. The null space of $S$ is spanned by the principal eigenvector of $A A^\top$, which is $\sqrt{w} = D_w^{1/2}\mathbf{1}$. Look at the vector $z = D_w^{-1/2} dw$ and denote $\sqrt{w} = D_w^{1/2}\mathbf{1}$, then
     \begin{equation*}
         \langle \sqrt{w}, z \rangle =  (\sqrt{w})^\top D_w^{-1/2} dw = \mathbf{1}^\top D_w^{1/2} D_w^{-1/2} dw = \mathbf{1}^\top dw.
     \end{equation*}
     Because the perturbation $dw$ strictly belongs to the tangent space of the probability simplex $T_w \Delta_n$, its elements must sum to zero: $\mathbf{1}^\top dw = 0$. Because $z$ is perfectly orthogonal to the null space, $z$ lies completely within the range space of $S$. Therefore, the projection operator $S S^\dagger$ mathematically acts as the identity matrix on $z$: $S S^\dagger z = z$, which yields
     \begin{equation*}
         \epsilon D_{w}^{1/2}S S^{\dagger}D_{w}^{-1/2}dw = \epsilon dw.
     \end{equation*}
\end{proof}

\begin{tcolorbox}
\begin{lemma} \label{lemma:lipschitz_constant}
Discrete Entropic Optimal Transport function $\text{OT}_{\epsilon}(\widehat{P}_w, \widehat{Q}_n)$ is strictly $L$-relatively smooth with respect to the KL divergence $\widehat{\text{KL}}(\widehat{P}_w, \widehat{P}_n)$, with 
\begin{equation*}
    L = \frac{\epsilon}{1 - \tau^2},
\end{equation*}
where $\tau = \frac{\exp (C_{\max}/\epsilon) - 1}{\exp (C_{\max} / \epsilon) + 1}$.
\end{lemma}
\end{tcolorbox}
\begin{proof}
    $\widehat{\text{KL}}(\widehat{P}_w \mid\mid \widehat{P}_n) = \sum_{i=1}^n w_i \log (n w_i)$.
    Let us define your distance-generating function, as in \cite{lu2018relatively},
    \begin{equation*}
        h(w) = \sum_{i=1}^n w_i \log (nw_i), \ \ \ w\in \mathbb{R}^n.
    \end{equation*}
    By definition, the Bregman divergence generated by $h$ between any two arbitrary points $x, y \in \Delta_n$ is:
    \begin{equation*}
        B_h(x, y) = h(x) - h(y) - \langle \nabla h(y), x-y \rangle.
    \end{equation*}
    If we evaluate $h(\widehat{P}_n)$:
    \begin{equation*}
        h(\widehat{P}_n) = \sum_{i=1}^n \frac{1}{n} \log\left(n \cdot \frac{1}{n}\right) = \sum_{i=1}^n \frac{1}{n} \log(1) = 0.
    \end{equation*}
    The gradient of $h(w)$ is $\nabla_i h(w) = \log(n w_i) + 1$, and
    \begin{equation*}
     \nabla_i h(\widehat{P}_n) = \log\left(n \cdot \frac{1}{n}\right) + 1 = 0 + 1 = 1.   
    \end{equation*}
    So the gradient vector is strictly the ones vector: $\nabla h(\widehat{P}_n) = \mathbf{1}$. Now plug this into the inner product:
    \begin{equation*}
        \langle \mathbf{1}, \widehat{P}_w - \widehat{P}_n \rangle = \sum_{i=1}^n \left(w_i - \frac{1}{n}\right) = \sum_{i=1}^n w_i - \sum_{i=1}^n \frac{1}{n} = 0.    
    \end{equation*}
    Substitute these values back into the Bregman divergence definition:
    \begin{equation*}
        B_h(w, \widehat{P}_n) = h(w) - 0 - 0 = h(w).
    \end{equation*}
    And since we already established that $h(w)$ is exactly the formulation for $\widehat{KL}(\widehat{P}_w, \widehat{P}_n)$, we get 
    \begin{equation} \label{eq:bregman_distance_equivalence}
        B_h(\widehat{P}_w, \widehat{P}_n) = h(w) = \widehat{KL}(\widehat{P}_w, \widehat{P}_n).
    \end{equation}
    By definition, $\text{OT}_{\epsilon}(\widehat{P}_w, \widehat{P}_n)$ is $L$-relatively smooth with respect to $\widehat{KL}(\widehat{P}_w, \widehat{P}_n)$ on the interior of the simplex if there exists a finite constant $L > 0$ such that for all valid tangent vectors $v \in T_w \Delta_n$ , meaning $\sum v_i = 0$, 
    \begin{equation} \label{relative_smoothness_condition}
        v^{\top}\nabla^2 \text{OT}_{\epsilon}(\widehat{P}_w, \widehat{P}_n) v \leq L \cdot v^{\top}\nabla^2 \widehat{\text{KL}}(\widehat{P}_w, \widehat{P}_n) v.
    \end{equation}
    Written in matrix notation, where $D_w = \text{diag}(w)$, 
    \begin{equation*}
        \nabla^2 \widehat{\text{KL}}(\widehat{P}_w, \widehat{P}_n) =  D_w^{-1}.
    \end{equation*}
    Therefore, the right-hand side of our relative smoothness condition is:
    \begin{equation*}
    v^\top \nabla^2 \widehat{\text{KL}}(\widehat{P}_w \mid \mid \widehat{P}_n) v = v^\top D_w^{-1} v = \sum_{i=1}^n \frac{v_i^2}{w_i}.    
    \end{equation*}
    From Lemma \ref{lemma:nabla_of_ot_epsilon},
    \begin{equation*}
        \nabla^2 f(w) = \epsilon D_w^{-1/2} (I - A A^\top)^\dagger D_w^{-1/2},
    \end{equation*}
    where $A = D_{w}^{-1/2}\pi D_{q}^{-1/2}$. We evaluate the left-hand side of the relative smoothness condition from Eq. (\ref{relative_smoothness_condition}):
    \begin{equation*}
        v^\top \nabla^2 \text{OT}_{\epsilon}(\widehat{P}_w, \widehat{P}_n) v = \epsilon \, v^\top D_w^{-1/2} (I - A A^\top)^\dagger D_w^{-1/2} v.    
    \end{equation*}
    Let us define a new vector $z = D_w^{-1/2} v$. Substituting $z$, the relative smoothness inequality we must prove becomes incredibly clean:
    \begin{equation*}
        \epsilon \, z^\top (I - A A^\top)^\dagger z \le L \, z^\top z.
    \end{equation*}
    This is a Rayleigh quotient of $(I - A A^{\top})^{\dagger}$. We simply need to find the maximum eigenvalue of the matrix $(I - A A^\top)^\dagger$ along the vector space spanned by $z$. Let us take the inner product of $z$ and the vector $\sqrt{w}$:
    \begin{equation*}
        \langle z, \sqrt{w} \rangle = \sum_{i=1}^n z_i \sqrt{w_i} = \sum_{i=1}^n \left( \frac{v_i}{\sqrt{w_i}} \right) \sqrt{w_i} = \sum_{i=1}^n v_i = 0.
    \end{equation*}
    Thus, the vector $z$ is strictly orthogonal to $\sqrt{w}$. Now, let us look at the matrix $A A^\top$:
    \begin{equation*}
        A A^{\top} = D_w^{-1/2} \pi D_q^{-1} \pi^\top D_w^{-1/2}.
    \end{equation*}
    Let us multiply this matrix by $\sqrt{w}$:
    \begin{equation*}
        A A^\top \sqrt{w} = D_w^{-1/2} \pi D_q^{-1} \pi^\top D_w^{-1/2} \sqrt{w}.    
    \end{equation*}
    Because $D_w^{-1/2} \sqrt{w} = \mathbf{1}_n$, and $\pi^\top \mathbf{1}_n = q$ (target marginal constraint), and $D_q^{-1} q = \mathbf{1}_n$, and $\pi \mathbf{1}_n = w$ (source marginal constraint):
    \begin{equation*}
        A A^\top \sqrt{w} = D_w^{-1/2} w = \sqrt{w}.
    \end{equation*}
    Therefore, the vector $\sqrt{w}$ is the principal eigenvector of $A A^\top$, with an exact eigenvalue of $\lambda_1 = 1$. Because $A A^\top$ is a symmetric, positive semi-definite matrix, the Spectral Theorem guarantees that its eigenvectors form an orthogonal basis. Since our vector $z$ is orthogonal to $\sqrt{w}$ (the first eigenvector), $z$ resides strictly in the subspace of the remaining eigenvectors. Therefore, the maximum value of $z^\top (I - A A^\top)^\dagger z / \Vert{}z\Vert{}^2$ is determined strictly by the second largest eigenvalue, $\lambda_2$, of $A A^\top$, i.e.
    \begin{equation*}
        z^\top (I - A A^\top)^\dagger z \le \frac{1}{1 - \lambda_2} \Vert{}z\Vert{}^2.
    \end{equation*}
    Further, we must prove that $\lambda_2$ is bounded strictly away from $1$, and that this bound is completely independent of $w$.

    %[\textbf{Probably remove these 2 paragraphs}]Let us define the transition matrix $M = D_{w}^{-1}\pi D_q^{-1}\pi^{\top}$. Because $w$ is in the interior of the simplex, $w_i > 0$. Therefore, the diagonal matrix $D_{w}^{1/2}$ is strictly positive and invertible. Let us define our change-of-basis matrix $P = D_{w}^{-1/2}$, thus $P^{-1} = D_w^{1/2}$. Let us apply the following transformation 
    %\begin{align*}
    %    P(A A^{\top})P^{-1} &= D_{w}^{-1/2} \left( D_{w}^{-1/2}\pi D_q^{-1}\pi^{\top}D_{w}^{-1/2} \right) D_w^{1/2} \\
    %    &=D_{w}^{-1/2}D_{w}^{-1/2}\pi D_q^{-1}\pi^{\top} \\
    %    &=D_{w}^{-1}\pi D_{q}^{-1}\pi^{\top}.
    %\end{align*}
    %Thus, $M$ and $A A^{\top}$ are similar matrix that represent the same linear operator under two different basis coordinate systems. Consequently, they share the exact same characteristic polynomial, and thus the exact same eigenvalues.

    Using \cite[Lemma 1]{franklin1989scaling}, the projective contraction ratio of any strictly positive matrix $U$ is
    \begin{equation*}
        \tau(U) = \frac{\sqrt{\theta(U)}-1}{\sqrt{\theta(U)}+1},
    \end{equation*}
    where $\theta(U)$ is the projective cross-ratio of $U$. Further, define three matrices
    \begin{itemize}
        \item $D_f = \text{diag}(\exp(f_1/\epsilon), \ldots, \exp(f_n / \epsilon))$;
        \item $K_{ij} = \exp(-C_{ij}/\epsilon)$;
        \item $D_g = \text{diag}(\exp(g_1/\epsilon), \ldots, \exp(g_n / \epsilon))$.
    \end{itemize}
    Thus,
    \begin{equation*}
        \pi = D_f K D_g, \ \ \  A = \underbrace{D_{w}^{-1/2}D_f}_{D_1} K \underbrace{D_g D_q^{-1/2}}_{D_2}.
    \end{equation*}
    Then, the projective cross-ratio of $A$ is 
    \begin{equation}
        \theta(A) = \underset{i,j,k,l}{\max}\frac{A_{ik}A_{jl}}{A_{jk}A_{il}}. 
    \end{equation}
    Substitute our factorization $A_{xy} = d_{1,x} K_{xy} d_{2,y}$, then
    \begin{equation*}
    \theta(A) = \max_{i, j, k, l} \frac{ (d_{1,i} K_{ik} d_{2,k}) (d_{1,j} K_{jl} d_{2,l}) }{ (d_{1,j} K_{jk} d_{2,k}) (d_{1,i} K_{il} d_{2,l}) } = \underset{i,j,k,l}{\max}\frac{K_{ik}K_{jl}}{K_{jk}K_{il}} = \theta(K).
    \end{equation*}
    So the projective cross-ratio of the data-dependent matrix $A$ is exactly equal to the projective cross-ratio of the bare kernel matrix $K$, and 
    \begin{equation*}
        \tau(A) = \tau(K) = \frac{\sqrt{\theta(K)} - 1}{\sqrt{\theta(K)} + 1}.    
    \end{equation*}
    Notice that
    \begin{equation*}
        \theta(K) = \max_{i, j, k, l} \frac{\exp(-C_{ik}/\epsilon) \exp(-C_{jl}/\epsilon)}{\exp(-C_{jk}/\epsilon) \exp(-C_{il}/\epsilon)} = \underset{i,j,k,l}{\max}\exp \left( \frac{-C_{ik} - C_{jl} + C_{jk} + C_{il}}{\epsilon} \right) \leq \exp \left( \frac{2 C_{\max}}{\epsilon} \right),   
    \end{equation*}
    and 
    \begin{equation*}
        \tau(K) \le \frac{\exp(C_{\max}/\epsilon) - 1}{\exp(C_{\max}/\epsilon) + 1}.    
    \end{equation*}
    Besides that,
    \begin{equation}
        \lambda_2(A A^\top) \overset{(\mathbf{i})}{\leq} \tau(A)^2 = \tau(K)^2.
    \end{equation}
    Let us prove ($\mathbf{i}$). First, by \cite[Theorem 4]{hopf1963inequality}, 
    \begin{equation} \label{ineq:hopf_theorem}
        \frac{|\lambda_2(A A^\top)|}{|\lambda_1(A A^{\top})|} \leq \tau(A A^{\top}).
    \end{equation}
    Ineq. (\ref{ineq:hopf_theorem}) and $\lambda_1(A A^\top) = 1$ yields
    \begin{equation*}
        \lambda_2(A A^\top) \leq \tau(A A^\top).
    \end{equation*}
    Besides that, \cite[Ineq. (3.7)]{seneta2006non} gives us
    \begin{equation*}
        \tau(A A^\top) \leq \tau(A) \tau(A^\top).
    \end{equation*}
    Finally, we will prove that $\theta(A^\top) = \theta(A)$, which yields $\tau(A^\top) = \tau(A)$. Let us write the formal definition of the cross-ratio for $A^\top$. We will use the variables $k, l$ to select its rows and $i, j$ to select its columns, and $A_{il} A_{jk} = A_{jk} A_{il}$:
    \begin{align*}
        \theta(A^\top) &= \max_{k, l, i, j} \frac{(A^\top)_{ki} (A^\top)_{lj}}{(A^\top)_{li} (A^\top)_{kj}} \\
        &= \max_{k, l, i, j} \frac{A_{ik} A_{jl}}{A_{il} A_{jk}} \\
        &=\max_{k, l, i, j} \frac{A_{ik} A_{jl}}{A_{jk} A_{il}}.
    \end{align*}
    The order in which we write the index variables under the $\max$ operator does not change the set of combinations being evaluated, i.e.
    \begin{equation*}
        \max_{k, l, i, j} (\cdot) = \max_{i, j, k, l} (\cdot),
    \end{equation*}
    which yields
    \begin{equation}
        \theta(A^\top) = \max_{i, j, k, l} \frac{A_{ik} A_{jl}}{A_{jk} A_{il}} = \theta(A).
    \end{equation}
    This ends the proof of ($\mathbf{i}$). Combining everything together, the Lipschitz constant is
    \begin{equation}
        L = \frac{\epsilon}{1 - \tau^2},
    \end{equation}
    where $\tau = \frac{\exp \left( C_{\max}/\epsilon \right) - 1}{\exp \left( C_{\max} / \epsilon \right) + 1}$.
\end{proof}

\section{Proof of Lemma \ref{lemma:optimization_error_kl_md}} \label{appendix_proof_of_opt_error}

\begin{proof}
Recall 
\begin{equation*}
    \widehat{F}_{\lambda}(w) = \text{OT}_{\epsilon}(\widehat{P}_w, \widehat{Q}_n) + \lambda \widehat{KL}(\widehat{P}_w, \widehat{P}_n).
\end{equation*}
Lemma \ref{lemma:lipschitz_constant} and Eq. (\ref{eq:bregman_distance_equivalence}) implies that $\widehat{F}_{\lambda}(w)$ is relatively smooth w.r.t. the function $h(w) = \widehat{KL}(\widehat{P}_w, \widehat{P}_n)$ with smoothness Lipschitz constant
\begin{equation*}
    L = \frac{\epsilon}{1 - \tau^2} + 1.
\end{equation*}
Besides that, since $\text{OT}_{\epsilon}(\widehat{P}_w, \widehat{Q}_n)$ is a convex function in $w$ \cite{feydy2019interpolating}, and $\widehat{KL}(\widehat{P}_w, \widehat{P}_n)$ is $1$ relatively strongly convex w.r.t. $h(w)$, $\widehat{F}_{\lambda}(w)$ is $\lambda$ relatively strongly convex w.r.t. $h(w)$. By applying \cite[Theorem 3.1]{lu2018relatively}, it yields
\begin{equation}
    \widehat{F}_{\lambda}(\widehat{w}^{(T)}) - \widehat{F}_{\lambda}(\widehat{w}_{\lambda}) \leq \lambda \frac{\widehat{KL}(\widehat{P}_{\widehat{w}_{\lambda}}, \widehat{P}_{\widehat{w}^{(0)}})}{\left( 1 + \frac{\lambda}{L - \lambda} \right)^T - 1}.
\end{equation}
Further, notice that $\widehat{KL}(\widehat{P}_{\widehat{w}_{\lambda}}, \widehat{P}_{\widehat{w}^{(0)}}) \leq \log n$ and denote $y = \lambda / (L - \lambda)$, which implies 
\begin{align*}
    \widehat{F}_{\lambda}(\widehat{w}^{(T)}) - \widehat{F}_{\lambda}(\widehat{w}_{\lambda}) &\leq \frac{\lambda \log n}{(1 + y)^T - 1} \\
    &\leq \frac{\lambda \log n (1 +y)^{-T}}{1  - \frac{1}{1+y}} \\
    &= \lambda \log n \left( 1 + y \right)^{-T}\frac{1}{1 - y}.
\end{align*}
Finally, since $y = \lambda/(L - \lambda)$, the result follows.
\end{proof}

\section{Proofs for Statistical Error (fixed-design)} \label{appendix:proof_for_statistical_error}
To bound Statistical Error, we will need \cite[Proposition 6]{mena2019statistical}.
\begin{lemma} \label{lemma_potential_bounds}
    Let $P$ and $Q$ be two $\sigma^2$-subgaussian distributions. Then there exist smooth optimal potentials $(f, g)$ for $\text{OT}_{\epsilon}(P, Q)$ s.t.
    \begin{align*}
        -d\sigma^2 \left(1 + \frac{1}{2}\left( \lVert x \rVert + \sqrt{2d}\sigma \right)^2\right) - 1 &\leq f(x) \leq \frac{1}{2}\left( \lVert x \rVert + \sqrt{2d}\sigma \right)^2,\\
        -d\sigma^2\left(1 + \frac{1}{2}\left(\lVert y \rVert + \sqrt{2d}\sigma \right)^2\right) - 1 &\leq g(y) \leq \frac{1}{2}\left( \lVert y \rVert + \sqrt{2d}\sigma \right)^2.
    \end{align*}
\end{lemma}

\begin{theorem} \label{lemma: empirical_statistical}
    Suppose that $Q$ is $\sigma^2$-subgaussian, then for any $\delta > 0$, with probability at least $1 - \delta$,
    \begin{equation}
        \sup_{w \in \Delta_n}\left| \text{OT}_{\epsilon}(\widehat{P}_w, \widehat{Q}_n) - \text{OT}_{\epsilon}(\widehat{P}_w, Q) \right| \leq \frac{c_{d, \epsilon, \sigma}}{\sqrt{n}} + c_1(d, \sigma^2) \sqrt{\frac{\log(1/\delta)}{n}} + c_2(d, \sigma^2)\frac{\log(1/\delta)}{n}.
    \end{equation}
    %\begin{equation}
    %    \mathbb{E}_Q \left[ \underset{w \in \Delta_n}{\sup}\left| R(w) - \widehat{R}(w) \right| \right] \leq C_{d, \sigma, \epsilon}\frac{1}{\sqrt{n}}.
    %\end{equation}
\end{theorem}
\begin{proof}
    We will follow the proof of \cite[Theorem 2]{mena2019statistical}. Specifically,
    \begin{equation}
        \left| \text{OT}_{\epsilon}(\widehat{P}_w, Q) - \text{OT}_{\epsilon}(\widehat{P}_w, \widehat{Q}_n) \right| \lesssim \underset{v \in \mathcal{F}_{\widetilde{\sigma}}}{\sup} \left|\int v(y)\left( dQ(y) - d\widehat{Q}_n(y) \right) \right|.
    \end{equation}
    Thus,
    \begin{align*}
        \underset{w \in \Delta_n}{\sup}\left| \text{OT}_{\epsilon}(\widehat{P}_w, Q) - \text{OT}_{\epsilon}(\widehat{P}_w, \widehat{Q}_n) \right| &\lesssim \underset{h \in \mathcal{F}_{\widetilde{\sigma}}}{\sup} \left| \int h(y)(dQ(y) - d\widehat{Q}_n(y)) \right| \\
        &= \sup_{h \in \mathcal{F}_{\widetilde{\sigma}}}\left| \frac{1}{n}\sum_{j=1}^n h(Y_j) - \mathbb{E}_{Q}[h] \right|\\ &\coloneqq \Phi(\widehat{Q}_n),
    \end{align*}
    and for any $0 < \eta < 1$,
    \begin{align*}
        \Phi(\widehat{Q}_n) &= \mathbb{E}[\Phi(\widehat{Q}_n)] + \left( \Phi(\widehat{Q}_n) - \mathbb{E}[\Phi(\widehat{Q}_n)] \right)\\
        &=\mathbb{E}[\Phi(\widehat{Q}_n)] + (\Phi(\widehat{Q}_n) - (1+\eta)\mathbb{E}[\Phi(\widehat{Q}_n)]) + \eta \mathbb{E}[\Phi(\widehat{Q}_n)]\\
        &=(1+\eta)\mathbb{E}[\Phi(\widehat{Q}_n)] + (\Phi(\widehat{Q}_n) - (1+\eta)\mathbb{E}[\Phi(\widehat{Q}_n)]).
    \end{align*}
    \cite[Proof of Theorem 2]{mena2019statistical} proved that 
    \begin{equation}
        \mathbb{E}[\Phi(\widehat{Q}_n)] \leq \frac{c_{d, \epsilon, \sigma}}{\sqrt{n}}.
    \end{equation}
    Now we must bound the deviation of $\Phi(\widehat{Q}_n) - (1+\eta)\mathbb{E}[\Phi(\widehat{Q}_n)]$ by using Talagrand's inequality. First, notice that Lemma \ref{lemma_potential_bounds} and $(a + b)^2 \leq 2 a^2 + 2b^2$ for any $a, b \geq 0$ gives us 
    \begin{equation}
        h(y) \leq 2d\sigma^2 + \lVert y \rVert^2.
    \end{equation}
    As for the lower bound, Lemma \ref{lemma_potential_bounds} yields
    \begin{align*}
        h(y) &\geq -d\sigma^2\left( 1 + \frac{1}{2}\left( 2 \lVert y \rVert^2 + 4d\sigma^2 \right) \right) - 1,\\
        h(y) &\geq -d\sigma^2(1 + \lVert y \rVert^2 + 2d\sigma^2)-1,\\
        h(y) &\geq -(d\sigma^2 + 2d^2\sigma^4 + 1) - d\sigma^2\lVert y \rVert^2.
    \end{align*}
    It implies 
    \begin{equation} \label{ineq:constants}
        |h(y)| \leq \underbrace{\max(2d\sigma^2, d\sigma^2 + 2d^2 \sigma^4 + 1)}_{A} + \underbrace{\max(1, d\sigma^2)}_{B}\lVert y \rVert^2.
    \end{equation}
    Define the sub-exponential (Orlicz) norm 
    \begin{equation*}
    \lVert X \rVert_{\psi_1} = \inf \{ C > 0: \mathbb{E}\psi_1\left( \frac{|X|}{C} \right) \leq 1 \},    
    \end{equation*}
    where $\psi_1 (x) = \exp(x) - 1, \ x \geq 0$, then Talagrand's inequality \cite[Theorem 4]{adamczak2008tail} is as follows.
    \begin{equation}
        \mathbb{P}\left( \Phi(\widehat{Q}_n) - (1+\eta)\mathbb{E}[\Phi(\widehat{Q}_n)] \geq t \right) \lesssim \exp \left( - c\min \left( \frac{nt^2}{V^2}, \frac{nt}{U} \right) \right),
    \end{equation}
    where $U = \lVert h(Y) \rVert_{\psi_1}$ and $V^2 = \sup_{h \in \mathcal{F}_{\widetilde{\sigma}}}\text{Var}(h(Y))$.

    \textbf{Step 1: bounding the sub-exponential norm ($U$):}
    \begin{equation*}
        U = \lVert A + B \lVert Y \rVert^2 \rVert_{\psi_1} \leq \lVert A \rVert_{\psi_1} + B \lVert \lVert Y \rVert^2 \rVert_{\psi_1}.
    \end{equation*}
    Notice that $\lVert A \rVert_{\psi_1} = \frac{A}{\ln 2}$. Because $Y$ is a $d$-dimensional $\sigma^2$-subgaussian vector, $\lVert Y \rVert^2$ behaves like a scaled Chi-square distribution, so $\lVert \lVert Y \rVert^2 \rVert_{\psi_1} \leq c_1 d \sigma^2$, which implies
    \begin{equation}
        U \leq \frac{A}{\ln 2} + B c_1d\sigma^2 = C_1(d, \sigma^2),
    \end{equation}
    where constants $A$ and $B$ are from Ineq. (\ref{ineq:constants}).

    \textbf{Step 2: bounding the weak variance ($V^2$):}
    \begin{equation*}
        V^2 \leq \mathbb{E}[h(Y)^2] \leq \mathbb{E}[(A + B \lVert Y \rVert^2)^2] \leq A^2 + 2AB\mathbb{E}[\lVert Y \rVert^2] + B^2 \mathbb{E}[\lVert Y \rVert^4].
    \end{equation*}
    Using the standard moments of a $d$-dimensional $\sigma^2$-subgaussian vector:
    \begin{itemize}
        \item $\mathbb{E}[\lVert Y \rVert^2] \leq d \sigma^2$,
        \item $\mathbb{E}[\lVert Y \rVert^4] \leq d(d+2)\sigma^4 \leq 3 d^2 \sigma^4$.
    \end{itemize}
    Substitute these moments, then 
    \begin{equation}
        V^2 \leq C_2(d, \sigma^2).
    \end{equation}
    Set $\delta = c_1\exp \left(-cn \min \left( \frac{t^2}{C_2(d, \sigma^2)}, \frac{t}{C_1(d, \sigma^2)} \right)\right)$, then it will imply that with probability at least $1 - \delta$,
    \begin{equation}
        \Phi(\widehat{Q}_n) - (1 + \eta)\mathbb{E}[\Phi(\widehat{Q}_n)] \leq C_1(d, \sigma^2)\sqrt{\frac{\log(1/\delta)}{n}} + C_2(d, \sigma^2)\frac{\log(1/\delta)}{n}.
    \end{equation}
\end{proof}

\section{Proof for random design} \label{appendix:alt_proof_random_design}
\begin{itemize}
    \item $X_1, \ldots, X_n \overset{i.i.d.}{\sim} P$ and $Y_1, \ldots, Y_n \overset{i.i.d.}{\sim} Q$ are independent samples on $\mathcal{X}$.
    \item Gibbs kernel $\mathbb{K}_{\epsilon}(x, y) = e^{-c(x, y)/\epsilon}$ generates an RKHS $\mathcal{H}_{\mathbb{K}_{\epsilon}}$ and the restriction operator $E_n(w) \coloneq \left( w(X_1), \ldots, w(X_n) \right)$.
    \item Define 
    \begin{equation}
        \mathcal{W}_M \coloneq \left\{ w \in \mathcal{H}_{\mathbb{K}_{\epsilon}}: \lVert w \rVert_{\mathcal{H}_{\mathbb{K}_{\epsilon}}} \leq M, w(x) \geq 0 \ \forall x \in \mathcal{X}, \int_{\mathcal{X}}w(x) dP(x) = 1 \right\}
    \end{equation}
    and $w^* \in \underset{w \in \mathcal{W}_M}{\text{argmin}}[\text{OT}_{\epsilon}(P_w, Q)]$, $S_n = \frac{1}{n}\sum_{i=1}^n w^*(X_i)$, and define
    \begin{equation}
    (\widetilde{w}_n^*)_i := \frac{w^*(X_i)}{n S_n} = \frac{w^*(X_i)}{\sum_{j=1}^n w^*(X_j)} \in \Delta_n \qquad (\text{when } S_n > 0).
    \end{equation}
    \end{itemize}
    \textbf{Step 1:} Split on the normalization $\mathcal{E} = \{ S_n \geq 1/2 \}$.

    Because $0 \le C \le C_{\max}$, every pair of probability measures satisfies $0 \le \mathrm{OT}_\epsilon(\mu, \nu) \le C_{\max}$, thus
    \begin{equation}
        \mathbb{E}_{P, Q}\left[ \text{OT}_{\epsilon}\left( \widehat{P}_{\widehat{w}^{(T)}}, Q \right) - \text{OT}_{\epsilon}\left( P_{w^*}, Q \right) \right] \leq \mathbb{E}_{P, Q}\!\left[\mathbf{1}_{\mathcal{E}}\bigl(\mathrm{OT}_\epsilon(\widehat{P}_{\widehat{w}^{(T)}}, Q) - \mathrm{OT}_\epsilon(P_{w^*}, Q)\bigr)\right] + C_{\max}\,\mathbb{P}_P(\mathcal{E}^c).
    \end{equation}
Since $w^*(X_1), \dots, w^*(X_n) \in [0, M]$ are i.i.d. with mean $1$, Hoeffding's inequality gives
\begin{equation}
    \mathbb{P}_P(\mathcal{E}^c) = \mathbb{P}_P\!\left(S_n - 1 < -\frac{1}{2}\right) \le \exp\!\left(-\frac{2n (1/2)^2}{M^2}\right) = \exp\!\left(-\frac{n}{2 M^2}\right).    
\end{equation}
By using $e^{-x} \le (2ex)^{-1/2}$ for all $x > 0$, it yields
\begin{equation*}
C_{\max}\,\mathbb{P}_P(\mathcal{E}^c) \le \frac{C_{\max} M}{\sqrt{e\,n}}.    
\end{equation*}
\textbf{Step 2:} Four-Term Telescoping Decomposition on $\mathcal{E}$. 

On $\mathcal{E}$, $S_n \ge \frac{1}{2} > 0$, so $\widetilde{w}_n^* = \frac{E_n w^*}{n S_n} \in \Delta_n$ is well-defined. Telescope around $\widehat{Q}_n$ and $\widetilde{w}_n^*$:
\begin{equation}
    \begin{aligned} \mathrm{OT}_\epsilon(\widehat{P}_{\widehat{w}^{(T)}}, Q) - \mathrm{OT}_\epsilon(P_{w^*}, Q) &= \underbrace{\mathrm{OT}_\epsilon(\widehat{P}_{\widehat{w}^{(T)}}, Q) - \mathrm{OT}_\epsilon(\widehat{P}_{\widehat{w}^{(T)}}, \widehat{Q}_n)}_{\text{(I)}} + \underbrace{\mathrm{OT}_\epsilon(\widehat{P}_{\widehat{w}^{(T)}}, \widehat{Q}_n) - \mathrm{OT}_\epsilon(\widehat{P}_{\widetilde{w}_n^*}, \widehat{Q}_n)}_{\text{(II)}} \\ &\quad + \underbrace{\mathrm{OT}_\epsilon(\widehat{P}_{\widetilde{w}_n^*}, \widehat{Q}_n) - \mathrm{OT}_\epsilon(\widehat{P}_{\widetilde{w}_n^*}, Q)}_{\text{(III)}} + \underbrace{\mathrm{OT}_\epsilon(\widehat{P}_{\widetilde{w}_n^*}, Q) - \mathrm{OT}_\epsilon(P_{w^*}, Q)}_{\text{(IV)}}. \end{aligned}.
\end{equation}
\textbf{Step 3:} Exact Bound on Term (II) (Optimization + KL Bias)

Adding and subtracting the KL penalties and using optimality of $\widehat{w}_\lambda$ over $\Delta_n$ together with $\widehat{\mathrm{KL}}(\widehat{P}_{\widehat{w}^{(T)}}, \widehat{P}_n) \geq 0$:
\begin{equation}
    \begin{aligned} \text{(II)} &= \underbrace{\widehat{F}_\lambda(\widehat{w}^{(T)}) - \widehat{F}_\lambda(\widehat{w}_\lambda)}_{\leq\,\mathrm{Opt}(T)} + \underbrace{\widehat{F}_\lambda(\widehat{w}_\lambda) - \widehat{F}_\lambda(\widetilde{w}_n^*)}_{\leq\, 0 \text{ since } \widetilde{w}_n^* \in \Delta_n} - \underbrace{\lambda\,\widehat{\mathrm{KL}}(\widehat{P}_{\widehat{w}^{(T)}} \mid \widehat{P}_n)}_{\geq\, 0} + \lambda\,\widehat{\mathrm{KL}}(\widehat{P}_{\widetilde{w}_n^*} \mid \widehat{P}_n) \\ &\leq \mathrm{Opt}(T) + \lambda\log(2 M). \end{aligned}
\end{equation}
It yields 
\begin{equation}
    \mathbb{E}_{P, Q}[\mathbf{1}_{\mathcal{E}}\,\text{(II)}] \le \mathrm{Opt}(T) + \lambda\log(2 M).
\end{equation}
\textbf{Step 4:} Uniform Target Sampling Bound on Terms (I) and (III)

For any $w \in \Delta_n$, let $(f_Q, g_Q)$ be optimal Schrödinger potentials for $\mathrm{OT}_\epsilon(\widehat{P}_w, Q)$. Because $0 \leq C \leq C_{\max}$, the Schrödinger system implies $osc(f_Q) = \underset{x \in \mathcal{X}}{\sup} [f_Q(x)] - \underset{x^\prime}{\inf} [f_Q(x^\prime)] \leq C_{\max}$, so $f_Q(X_i) \in [0, C_{\max}]$ for all $i$. Defining $v_Q$ everywhere on $\mathcal{X}$ via its exact $c$-transform,
\begin{equation*}
g_Q(y) := -\epsilon\log\bigl(h_{w, u_Q}(y)\bigr), \qquad h_{w, u_Q}(y) := \sum_{i=1}^n w_i e^{f_Q(X_i)/\epsilon}\,\mathbb{K}_\epsilon(X_i, y),    
\end{equation*}
ensures $\int e^{(f_Q(x) + g_Q(y) - c(x, y))/\epsilon}\, d\widehat{P}_w(x) = 1$ for every $y \in \mathcal{X}$. Thus $(f_Q, g_Q)$ is dual-feasible for $\mathrm{OT}_\epsilon(\widehat{P}_w, \widehat{Q}_n)$ with zero exponential penalty term:
\begin{equation*}
\mathrm{OT}_\epsilon(\widehat{P}_w, \widehat{Q}_n) \geq \int f_Q\, d\widehat{P}_w + \int g_Q\, d\widehat{Q}_n \implies \mathrm{OT}_\epsilon(\widehat{P}_w, Q) - \mathrm{OT}_\epsilon(\widehat{P}_w, \widehat{Q}_n) \le \mathbb{E}_Q[g_Q(Y)] - \frac{1}{n}\sum_{j=1}^n g_Q(Y_j).   
\end{equation*}
Moreover, uniformly over all $w \in \Delta_n$ and $f_Q$
\begin{itemize}
    \item $h_{w, u_Q}(y) \in [e^{-C_{\max}/\epsilon}, e^{C_{\max}/\epsilon}]$ for all $y \in \mathcal{X}$, and
    \item $\Vert{}h_{w, u_Q}\Vert{}_{\mathcal{H}_{\mathbb{K}_\epsilon}} \leq \sum_{i=1}^n w_i e^{f_Q(X_i)/\epsilon}\,\Vert{}\mathbb{K}_\epsilon(X_i, \cdot)\Vert{}_{\mathcal{H}_{\mathbb{K}_\epsilon}} \leq e^{C_{\max}/\epsilon} =: R$.
\end{itemize}
Define the deterministic function class (independent of $\{X_i\}$ and $w$)
\begin{equation*}
    \mathcal{V} := \Bigl\{ y \mapsto -\epsilon\log h(y) \;:\; h \in \mathcal{H}_{\mathbb{K}_\epsilon},\; \Vert{}h\Vert{}_{\mathcal{H}_{\mathbb{K}_\epsilon}} \le R,\; h(y) \in [e^{-C_{\max}/\epsilon}, e^{C_{\max}/\epsilon}] \;\forall y \in \mathcal{X} \Bigr\}.
\end{equation*}
Then $\text{(I)} \le \sup_{g \in \mathcal{V}}\bigl(\mathbb{E}_Q[g(Y)] - \frac{1}{n}\sum_{j=1}^n g(Y_j)\bigr)$. Because $\mathcal{E}$ depends only on $\{X_i\}$ and is independent of $\{Y_j\}$, and $\mathbb{E}_Q[\sup_{g \in \mathcal{V}}(\mathbb{E}_Q[g] - \widehat{\mathbb{E}}_n[g])] \ge \sup_{g \in \mathcal{V}} 0 = 0$, we have
\begin{equation}
    \mathbb{E}_{P, Q}[\mathbf{1}_{\mathcal{E}}\,\text{(I)}] \le \mathbb{P}_P(\mathcal{E})\,\mathbb{E}_Q\!\left[\sup_{g \in \mathcal{V}}\!\left(\mathbb{E}_Q[g(Y)] - \frac{1}{n}\sum_{j=1}^n g(Y_j)\right)\right] \le 2\,\mathbb{E}_{Q, \sigma}\!\left[\sup_{g \in \mathcal{V}} \frac{1}{n}\sum_{j=1}^n \sigma_j g(Y_j)\right],    
\end{equation}
where $\sigma_1, \dots, \sigma_n$ are i.i.d. Rademacher variables. On $[e^{-C_{\max}/\epsilon}, e^{C_{\max}/\epsilon}]$, the map $\varphi(t) := -\epsilon\log t$ has Lipschitz constant $L_\varphi = \sup_t \vert{}\varphi'(t)\vert{} = \epsilon e^{C_{\max}/\epsilon}$. Applying one-sided Talagrand contraction and the standard RKHS Rademacher bound gives
\begin{equation*}
    \begin{aligned} \mathbb{E}_{P, Q}[\mathbf{1}_{\mathcal{E}}\,\text{(I)}] &\le 2 L_\varphi\,\mathbb{E}_{Q, \sigma}\!\left[\sup_{\Vert{}h\Vert{}_{\mathcal{H}_{\mathbb{K}_\epsilon}} \le R} \frac{1}{n}\sum_{j=1}^n \sigma_j h(Y_j)\right] \\ &= \frac{2 L_\varphi R}{n}\,\mathbb{E}_{Q, \sigma}\!\left\Vert{}\sum_{j=1}^n \sigma_j \mathbb{K}_\epsilon(\cdot, Y_j)\right\Vert{}_{\mathcal{H}_{\mathbb{K}_\epsilon}} \le \frac{2 L_\varphi R}{n}\,\mathbb{E}_Q\!\left[\sqrt{\sum_{j=1}^n \mathbb{K}_\epsilon(Y_j, Y_j)}\right] \le \frac{2 \epsilon  e^{2 C_{\max}/\epsilon}}{\sqrt{n}}. \end{aligned}
\end{equation*}
By the exact symmetric dual argument swapping $Q$ and $\widehat{Q}_n$ at $w = \widetilde{w}_n^*$, Term (III) is bounded by $\sup_{g \in \mathcal{V}}\bigl(\frac{1}{n}\sum_{j=1}^n g(Y_j) - \mathbb{E}_Q[g(Y)]\bigr)$, which has the identical Rademacher bound:
\begin{equation*}
    \mathbb{E}_{P, Q}[\mathbf{1}_{\mathcal{E}}\,\text{(III)}] \le \frac{2 \epsilon  e^{2 C_{\max}/\epsilon}}{\sqrt{n}}.
\end{equation*}
\textbf{Step 5:} Source Restriction Bound on Term (IV)

Let $(f_*, g_*)$ be optimal potentials for $\mathrm{OT}_\epsilon(\widehat{P}_{\widetilde{w}_n^*}, Q)$ shifted so that $g_*(y) \in [0, C_{\max}]$ for all $y \in \mathcal{X}$, with exact $c$-transform
\begin{equation*}
    f_*(x) := -\epsilon\log\bigl(h_{g_*}(x)\bigr), \qquad h_{g_*}(x) := \int_{\mathcal{X}} e^{g_*(y)/\epsilon}\,\mathbb{K}_\epsilon(x, y)\, dQ(y).
\end{equation*}
Then $h_{g_*}(x) \in [e^{-C_{\max}/\epsilon}, e^{C_{\max}/\epsilon}]$ (so $\vert{}f_*(x)\vert{} \le C_{\max}$) and $\Vert{}h_{g_*}\Vert{}_{\mathcal{H}_{\mathbb{K}_\epsilon}} \le \int e^{g_*(y)/\epsilon}\Vert{}\mathbb{K}_\epsilon(\cdot, y)\Vert{}_{\mathcal{H}_{\mathbb{K}_\epsilon}}\, dQ(y) \leq R$, so $f_* \in \mathcal{V}$. Because $(f_*, g_*)$ is dual-feasible for $\mathrm{OT}_\epsilon(P_{w^*}, Q)$ with zero exponential penalty term, 
\begin{equation}
    \text{(IV)} \leq \int_{\mathcal{X}} f_*(x)\, d\bigl(\widehat{P}_{\widetilde{w}_n^*} - P_{w^*}\bigr)(x) = \frac{1}{n S_n}\sum_{i=1}^n w^*(X_i) f_*(X_i) - \mathbb{E}_P\bigl[w^*(X) f_*(X)\bigr].
\end{equation}
Split off the random normalization $S_n$ via $\frac{1}{S_n} - 1 = \frac{1 - S_n}{S_n}$:
\begin{equation*}
    \text{(IV)} \leq \underbrace{(1 - S_n)\sum_{i=1}^n (\widetilde{w}_n^*)_i f_*(X_i)}_{\text{(IVa)}} + \underbrace{\frac{1}{n}\sum_{i=1}^n w^*(X_i) f_*(X_i) - \mathbb{E}_P\bigl[w^*(X) f_*(X)\bigr]}_{\text{(IVb)}}.    
\end{equation*}
\begin{itemize}
    \item Because $\sum_i (\widetilde{w}_n^*)_i f_*(X_i)$ is a convex combination of values in $[-C_{\max}, C_{\max}]$, $\vert{}\text{(IVa)}\vert{} \le C_{\max}\vert{}1 - S_n\vert{}$. Using $\mathrm{Var}_P(w^*(X)) \le \mathbb{E}_P[w^*(X)^2] \leq  M\,\mathbb{E}_P[w^*(X)] = M$ and Jensen's inequality:
    \begin{equation*}
        \mathbb{E}_P\bigl[\mathbf{1}_{\mathcal{E}}\,\text{(IVa)}\bigr] \le C_{\max}\,\mathbb{E}_P\bigl[\vert{}1 - S_n\vert{}\bigr] \le C_{\max}\sqrt{\frac{\mathrm{Var}_P(w^*(X))}{n}} \le C_{\max}\sqrt{\frac{ M}{n}}.
    \end{equation*}
    \item Taking the absolute supremum over $f \in \mathcal{V}$ (which is pointwise non-negative, allowing $\mathbf{1}_{\mathcal{E}}$ to be dropped cleanly) and applying symmetrization:
    \begin{equation*}
        \mathbb{E}_P\bigl[\mathbf{1}_{\mathcal{E}}\,\text{(IVb)}\bigr] \le 2\,\mathbb{E}_{P, \sigma}\!\left[\sup_{f \in \mathcal{V}} \left\vert{}\frac{1}{n}\sum_{i=1}^n \sigma_i\, w^*(X_i)\, f(X_i)\right\vert{}\right].
    \end{equation*}
    Center at $1 \in [e^{-C_{\max}/\epsilon}, e^{C_{\max}/\epsilon}]$ by writing $f(x) = \tilde{\varphi}(h(x) - 1)$ with $\tilde{\varphi}(s) := -\epsilon\log(1 + s)$, which satisfies $\tilde{\varphi}(0) = 0$ and is $L_\varphi$-Lipschitz ($L_\varphi = \epsilon e^{C_{\max}/\epsilon}$). Conditional on $\{X_i\}$, define for each $i$ the scaled contraction
    \begin{equation*}
        \phi_i(t) := \begin{cases} \dfrac{w^*(X_i)}{L_\varphi}\,\tilde{\varphi}\!\left(\dfrac{t}{w^*(X_i)}\right), & w^*(X_i) > 0, \\ 0, & w^*(X_i) = 0. \end{cases}
    \end{equation*}
    Each $\phi_i$ satisfies $\phi_i(0) = 0$, $\vert{}\phi_i(t) - \phi_i(t')\vert{} \le \vert{}t - t'\vert{}$, and $L_\varphi\,\phi_i\bigl(w^*(X_i)(h(X_i) - 1)\bigr) = w^*(X_i)\,f(X_i)$. Applying Ledoux–Talagrand contraction conditional on $\{X_i\}$ and the triangle inequality:
    \begin{equation*}
        \begin{aligned} \mathbb{E}_\sigma\!\left[\sup_{f \in \mathcal{V}} \left\vert{}\frac{1}{n}\sum_{i=1}^n \sigma_i\, w^*(X_i)\, f(X_i)\right\vert{}\right] &\leq 2 L_\varphi\,\mathbb{E}_\sigma\!\left[\sup_{\Vert{}h\Vert{}_{\mathcal{H}_{\mathbb{K}_\epsilon}} \le R} \left\vert{}\frac{1}{n}\sum_{i=1}^n \sigma_i\, w^*(X_i)\bigl(h(X_i) - 1\bigr)\right\vert{}\right] \\ &\le 2 L_\varphi \left( \frac{R}{n}\,\mathbb{E}_\sigma\!\left\Vert{}\sum_{i=1}^n \sigma_i w^*(X_i)\mathbb{K}_\epsilon(X_i, \cdot)\right\Vert{}_{\mathcal{H}_{\mathbb{K}_\epsilon}} + \mathbb{E}_\sigma\!\left\vert{}\frac{1}{n}\sum_{i=1}^n \sigma_i w^*(X_i)\right\vert{} \right) \\ &\leq 2 L_\varphi\bigl( R + 1\bigr)\,\frac{1}{n}\sqrt{\sum_{i=1}^n w^*(X_i)^2}. \end{aligned}
    \end{equation*}
    Multiplying by $2$ from symmetrization, taking $\mathbb{E}_P$, and using Jensen with $\mathbb{E}_P[w^*(X)^2] \leq M$ yields
    \begin{equation*}
        \mathbb{E}_P\bigl[\mathbf{1}_{\mathcal{E}}\,\text{(IVb)}\bigr] \le 4\epsilon e^{C_{\max}/\epsilon}\bigl(e^{C_{\max}/\epsilon} + 1\bigr)\sqrt{\frac{M}{n}}.    
    \end{equation*}
    Summing Steps 1, 3, 4, and 5 gives the exact non-asymptotic bound
    $$\begin{aligned} \mathbb{E}_{P, Q}\!\left[\mathrm{OT}_\epsilon(\widehat{P}_{\widehat{w}^{(T)}}, Q) - \mathrm{OT}_\epsilon(P_{w^*}, Q)\right] &\le \mathrm{Opt}(T) + \lambda\log(2 M) \\ &\quad + \frac{4\epsilon e^{2 C_{\max}/\epsilon} + \left[C_{\max} + 4\epsilon e^{C_{\max}/\epsilon}\bigl(e^{C_{\max}/\epsilon} + 1\bigr)\right]\sqrt{ M} + \frac{C_{\max} M}{\sqrt{e}}}{\sqrt{n}}, \end{aligned}$$
\end{itemize}

\end{document}